\documentclass[10pt,twocolumn,letterpaper]{article}

\usepackage[pagenumbers]{cvpr}      

\usepackage{multirow}

\usepackage{colortbl}
\definecolor{dsbg}{HTML}{E4EEF9}   
\definecolor{ourbg}{HTML}{FDEEDD}  
\DeclareRobustCommand{\ds}[1]{{\setlength{\fboxsep}{1pt}\colorbox{dsbg}{#1}}}
\DeclareRobustCommand{\ourhl}[1]{{\setlength{\fboxsep}{1pt}\colorbox{ourbg}{#1}}}

\definecolor{cvprblue}{rgb}{0.21,0.49,0.74}
\usepackage[pagebackref,breaklinks,colorlinks,allcolors=cvprblue]{hyperref}

\def\confName{CVPR}
\def\confYear{2027}

\title{Does Reasoning Autonomously Drive? Enforcing Reasoning In VLAs with REnF}

\author{
Anh-Dung Dinh$^{1}$\quad
Vuong Sy Thang$^{2}$\quad
Nguyen Ngoc Viet$^{2}$\quad
Flora D. Salim$^{1}$\\
$^{1}$School of Computer Science and Engineering, UNSW Sydney\\
$^{2}$Faculty of Mathematics, Mechanics and Informatics, VNU University of Science\\
{\tt\small \{harry.dinh1, flora.salim\}@unsw.edu.au \quad \{23001940, 23001954\}@hus.edu.vn}
}

\begin{document}
\maketitle
\begin{abstract}
Reasoning is expected to help vision-language-action (VLA) models drive
in out-of-distribution (OOD) situations. However, recent works challenge
this expectation, showing that reasoning tokens bear little causal
relationship to the predicted actions. This raises the question of how
reasoning VLAs act in extreme driving cases and OOD situations. This work
provides a systematic view of the problem. Our analysis shows that
reasoning carries real information, but it is systematically
\emph{ignored} during trajectory production in normal driving. In most
driving scenes the vehicle only needs to go straight ahead, so the models
learn to produce their final straight driving action without the need of reading the reasoning tokens.
In OOD and extreme driving situations, the reasoning tokens become
significantly more relevant to the trajectory, yet they continue to be
ignored. This combination is the root cause of the weak causal
relationship between reasoning and action. We propose a method, named Reasoning
Enforcement (REnF), that strengthens the influence of the
reasoning tokens during trajectory sampling. One important observation is
that in extreme driving and OOD situations, the reasoning model is also
more likely to hallucinate. To limit the consequences of hallucinated
reasoning in these cases, we propose the VLA Trajectory Scorer (VLATS), a scorer trained on NavSIM with trajectories from the VLAs and from REnF. It detects the trajectories, obtained through reasoning, that would cause accidents with other objects or leave the map. Together, REnF and VLATS achieve 15\% to 35\% improvement on OOD settings and hard driving cases. 
\end{abstract}    
\section{Introduction}
\label{sec:intro}

Traditional Autonomous Driving is facing the problem of Out-of-distribution and long-tail scenarios. Because of that, the research community is paying attention to vision-language-action (VLAs) models with the focus on reasoning capabilities to cope with extreme driving experience. \citep{sima2024drivelm,openemma2024xiaomi,autovla2024,alpamayo2024nvidia,jang2025onevl}.

Compared to the previous generation of end-to-end learned planners, VLA
models inherit the compositional generalization of large multimodal
backbones, and, following the chain-of-thought (CoT) success in
language reasoning \citep{wei2022chain,wang2023self-consistency}, they
have adopted an intermediate ``reasoning'' stage before the trajectory
answer. The recent results show that VLA models with reasoning could achieve very high PDMS score on \ds{NAVSIM} dataset \citep{autovla2024,jang2025onevl}.

\begin{figure*}[htpb!]
\centering
\includegraphics[width=\textwidth]{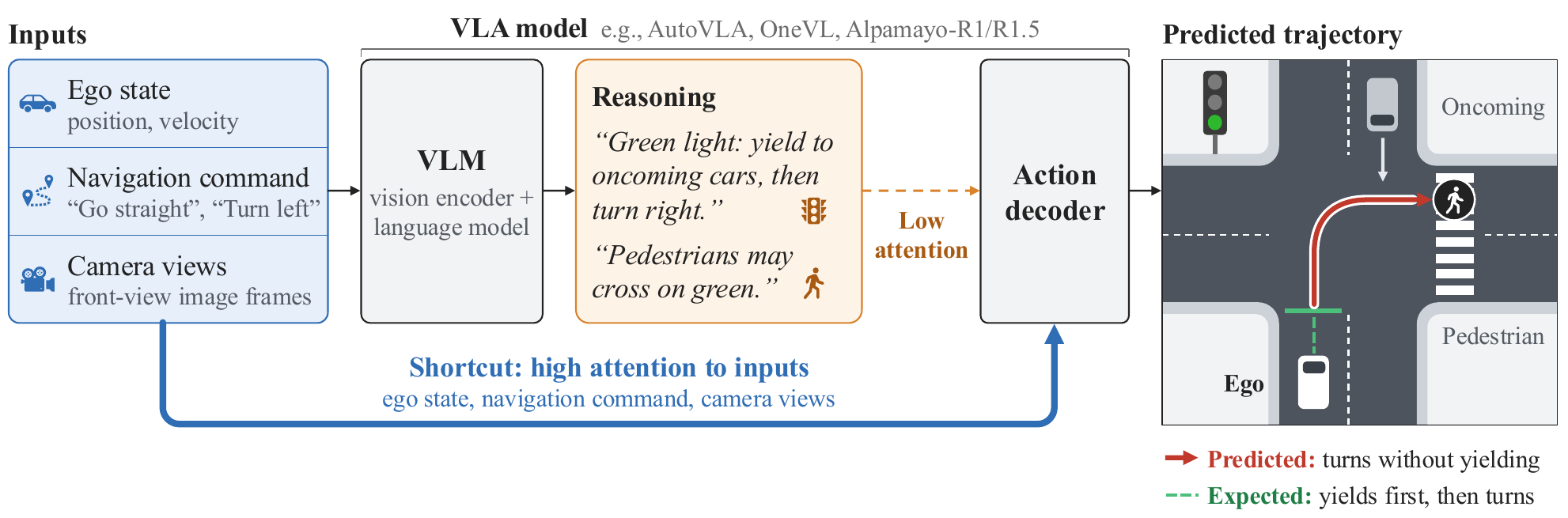}
\caption{Action heads often decide the actions based on the shortcut from vision, ego states and navigation commands even when reasoning information is helpful. In the figure, the green light is on with the warning sign about pedestrians. This is one of the very popular cases that requires the car to behave differently and needs the help of reasoning instead of ego information or navigation commands}
\label{fig:isolation-diagram}
\end{figure*}

Reasoning is expected to help exactly where end-to-end policies fail:
the long-tail, out-of-distribution situations. There are two flavors dominate.
\textbf{World-model reasoning} approaches
\citep{hu2023gaia,dreamvla2024,cosmos2024nvidia}
have the model predict future visual state and use the imagined future
to condition action selection. \textbf{Text-CoT-before-action}
approaches
\citep{openemma2024xiaomi,sima2024drivelm,drivemlm2024,alpamayo2024nvidia,autovla2024}
have the model emit a natural-language rationale (``the pedestrian is
crossing; slow to $5\,\mathrm{m/s}$'') before the waypoint sequence.
Latency-sensitive follow-ups \emph{compress} the reasoning trace into a
small set of \emph{latent} CoT tokens prefilled in a single parallel
pass
\citep{goyal2023speculative,coconut2024deepseek,jang2025onevl}.

However, recent research contests this expectation with three strong pieces of evidence.
First, without reasoning, a model can
still achieve similar levels of performance: NoRD
\citep{nord2024noreasoning} reports that a trajectory-only baseline
with matched parameter count matches or beats several published CoT
models. Second, the reasoning content
and the output trajectory are often inconsistent with each other, or
the stated rationale does not match the executed action
\citep{turpin2023language,stechly2023chain}.
And finally, the reasoning tokens do not reflect the real driving
scene: they hallucinate objects and situations that are not there
\citep{xie2025drivebench}. From these observations, the community starts to suspect the ideas of introducing reasoning into autonomous driving due to the high cost of reasoning tokens. 

This work analyses those observations, and provides further insight of the reasons for the poor performance of reasoning in autonomous driving. We show that 
reasoning is not useless, but it is systematically \emph{ignored} in normal
driving. Most of the driving scene is the straightforward driving, the model only needs to observe the historical trajectory to predict the future trajectory leading to the attention toward reasoning tokens is trained to become very low. Reasoning makes the most relevant during the extreme driving scenes where the reasoning command could be ``turn left and slightly move right to avoid the kerb-parking car''. This provides real information for the car to act. However, even in these scenarios, the model still keeps low attention toward reasoning tokens, leading to little impact on the final trajectory to drive safely. Figure \ref{fig:isolation-diagram} shows an illustration of the reasoning failure in autonomous driving. Further analysis is available in section \ref{sec:perturbation}. One thing needs noticing is that  OOD in these scenes causes the reasoning models to also face high chance of  hallucination due to the low number of parameters as a constraint for autonomous driving models. As a result, we also introduces the scheme on how to reduce the bad effects of reasoning in case of hallucination.

This diagnosis leads to two proposals. First, \textbf{Reasoning
Enforcement} enhances the reading of the reasoning
tokens during trajectory sampling. We do so by amplifying the reasoning's
contribution at decoding time. Second, because the amplified reasoning
can be hallucinated, we propose the VLA Trajectory Scorer (VLATS), adapted from GTRS \citep{li2025gtrs}, to let it work as a poor trajectory detector on different datasets outside of \ds{NavSIM} \cite{dauner2024navsim}.

Overall, we have 3 main contributions (1) \textbf{Analysis on reasoning ignorance}: a model-agnostic intervention
that quantifies how much a VLA's trajectory actually depends on its
reasoning (\Cref{sec:perturbation}).
(2) \textbf{REnF}, a training-free inference
recipe that enforces the reading of the reasoning tokens (\Cref{sec:rcon}). (3) \textbf{VLATS}, a camera-only trajectory scorer trained on VLA trajectories, which gates the enforced trajectory against the base one so that a hallucinated reasoning cannot degrade the output (\Cref{sec:method-gate-training}). After all, we benchmark our methods on different datasets with extreme driving settings and show that \textbf{REnF} combined with \textbf{VLATS} would produce consistently better performance than the baseline around 15 to 20\% and up to 35\% in OOD settings. 
\section{Related Work}
\label{sec:related}

\textbf{Reasoning in language and driving VLAs.}
CoT prompting \citep{wei2022chain} and its successors
\citep{wang2023self-consistency,yao2023tree,kojima2022zero} improve language reasoning, and
latent CoT keeps the trace inside hidden states
\citep{coconut2024deepseek,goyal2023speculative,jang2025onevl}, which fits the latency budget
of driving. Driving VLAs put perception, language and action in one token stream
\citep{sima2024drivelm,openemma2024xiaomi,alpamayo2024nvidia,autovla2024,xu2024drivegpt4},
and world models condition the action on an imagined future
\citep{hu2023gaia,cosmos2024nvidia,dreamvla2024}. We target the reasoning stage inside that
stream, measured per scene on \ds{NAVSIM} \citep{dauner2024navsim}. CoT often diverges from the computation a model performs
\citep{stechly2023chain,turpin2023language}, and trajectory-only
baselines of matched capacity can match CoT-augmented drivers \citep{nord2024noreasoning}.
Our isolation experiment is a task-scoped relative of activation patching
\citep{meng2022locating,geiger2021causal,vig2020investigating}, with the novelty in the
object of study, VLA reasoning.

\textbf{Concurrent work.}
VLADriveBench \citep{vladrivebench2026} splices a substitute chain of thought into ORION
and Alpamayo and finds that ORION's reasoning has no semantic effect while Alpamayo
responds to targeted injections such as ``brake'' with a large effect size. The results
are consistent with ours and cannot settle the question asked here, for two reasons. The
injections are instructions chosen to move the car, so they test whether the reasoning
channel \emph{can} steer the action; whether the model is \emph{driven} by its own
reasoning is a question of magnitude relative to the other inputs, and the benchmark has
no ego comparator. A shift that is significant on its own can still sit an order of
magnitude below the ego shift, which is what \Cref{tab:easy-vs-hard-shift} shows for
Alpamayo-R1. The benchmark also leaves its ORION and Alpamayo split unexplained; under a
relative measure the two models sit on one axis, at different distances from the ego
channel. Furthermore, these  works target chain-of-causation (CoC) reasoning, so the effect of latent reasoning on the driving action is still an open question. In this work, we investigate four types of reasoning: CoC, chain-of-thought (CoT), latent CoT and latent world-model reasoning.

\section{Preliminaries: VLA for Autonomous Driving}
\label{sec:preliminaries}

\textbf{Common interface.}
Every driving VLA we consider maps a multimodal observation
$x = (I, e, c) \in \mathcal{X}$ to a short future trajectory. Here $I = (I^{1},\dots,I^{K})$
are the $K$ surround-view camera frames, $e \in \mathbb{R}^{d_e}$ is the ego state (velocity,
acceleration, and a short kinematic history), and
$c \in \mathcal{C} = \{\textsc{left}, \textsc{forward}, \textsc{right}\}$ is the navigation
Command. The action is a $T$-step trajectory in the ego frame,
$y = (y_1,\dots,y_T) \in \mathcal{Y} = \mathbb{R}^{3T}$ with
$y_t = (p^{x}_{t}, p^{y}_{t}, \theta_t)$. Both classes encode the observation once into
$h = f_\theta(x) \in \mathbb{R}^{n \times d}$, emit $y$ autoregressively over tokenized
waypoints, decode greedily at test time, and are trained by teacher forcing against a logged
expert trajectory $y^{\mathrm{GT}}$. They differ in what the trajectory is generated from besides $h$.

\textbf{Non-reasoning VLAs.}
The trajectory is generated from $h$ alone,
$p_\theta(y \mid h) = \prod_{t=1}^{T} p_\theta(y_t \mid y_{<t},\, h)$.
Perception-to-planning stacks and diffusion or anchor-based planners fall here
\citep{chitta2022transfuser,hu2023uniad,jiang2023vad,liao2025diffusiondrive}.

\textbf{Reasoning VLAs.}
The model draws a reasoning variable $r \in \mathcal{R}$ from $h$, then generates the trajectory from $r$ alongside $h$:
\begin{equation}
    p_\theta(y \mid r,\, h) \;=\; \prod_{t=1}^{T} p_\theta(y_t \mid y_{<t},\, r,\, h),
    \qquad
    r \;\sim\; p_\theta(r \mid h).
    \label{eq:reasoning}
\end{equation}
The class is defined by the presence of this stage. Whether the model uses the $r$ it has generated
is the empirical question we ask. Two realisations cover the driving VLAs of interest.
\begin{itemize}[leftmargin=1.2em,itemsep=1pt,topsep=2pt,parsep=0pt]
\item \textbf{Explicit tokens.} $r$ is a token string, $\mathcal{R} = \mathcal{V}^{\le m}$ the
strings of length at most $m$ over the vocabulary $\mathcal{V}$, drawn by ordinary decoding and
taken at the mode $\hat{r} = \arg\max_{r} p_\theta(r \mid h)$ at inference. Language-CoT and
CoC driving models sit here
\citep{sima2024drivelm,xu2024drivegpt4,jiang2024senna,autovla2024,alpamayo2024nvidia}.
\item \textbf{Latent.} $r$ is a block of hidden states, $\mathcal{R} = \mathbb{R}^{s \times d}$,
carried at $s$ \emph{reasoning slots} that the model reserves in the response prefix ahead of
the trajectory span. The draw is deterministic, $r = \mu_\theta(h)$, so the trajectory is conditioned on one $r$ per scene. Resolved by depth, $r = \{ r_\ell \}_{\ell=1}^{L}$ are the states at those
positions after each of $L$ layers, consumed through causal
attention rather than a dedicated
port.
\end{itemize}

In this work, we are showing that VLAs are ignoring different types of reasoning (CoC reasoning \citep{alpamayo2024nvidia, fu2025orionholisticendtoendautonomous}, CoT reasoning \citep{autovla2024} and latent worldmodel/CoT \citep{onevl2025xiaomi}). 
\section{Analysis}
\label{sec:perturbation}


This section investigates the problem of inconsistency between trajectory and reasoning. We study three reasoning VLAs that cover the main forms of reasoning used in
driving: latent world-model and latent CoT reasoning
(OneVL, \citealp{jang2025onevl}), explicit text CoT reasoning
(AutoVLA, \citealp{autovla2024}) and CoC reasoning
(Alpamayo-R1, \citealp{alpamayo2024nvidia}). On each of them we run two probes at
inference time: we substitute the reasoning and measure how far the produced
trajectory moves, and we measure how much attention the model spends on the
reasoning tokens while it produces the trajectory, against the attention it
spends on the ego state, the navigation command and the visual tokens. The first
probe says how much of the action depends on the reasoning, and the second says
whether the model reads the reasoning at all. Later in the section, we show how often the reasoning hallucinates in extreme driving.

\subsection{The ignorance of reasoning}
\label{sec:evidence-easy}

We intervene on the reasoning and on the ego state, one at a time, and measure how far
the trajectory moves; we then measure the attention mass the trajectory-decoding
position places on each. The intervention carries the causal claim, the attention
locates it.

\textbf{Substituting the reasoning.} From \Cref{eq:reasoning}, we fix $x = (I, e, c)$ and draw two trajectories that differ
only in the reasoning the trajectory is generated from:
\begin{equation}
    y \sim p_{\theta}(y \mid r,\, h), \qquad \hat{y} \sim p_{\theta}(y \mid \hat{r},\, h),
    \label{eq:substitution}
\end{equation}
where $r$ is the model's own reasoning and $\hat{r}$ a substitute, written into the $s$
reasoning slots through layer hooks for the latent model and spliced into the reasoning
span for the explicit-token models. Two substitutes are used. The first, $r_{\sim p(r)}$, is a draw from the marginal of the
reasoning across scenes, realised as the reasoning of a random scene whose motion sign
$\mathrm{sign}(y_{T}[1])$ is opposite to the target's (\textsc{left} $\leftrightarrow$
\textsc{right}), the maximum-difference setting that stays inside the model's own
reasoning distribution. The second, $r_{\mu} = \frac{1}{N}\sum_{i=1}^{N} r^{(i)}$, is
the mean of the reasoning over $N = 30$ calibration scenes.

\textbf{Substituting the ego state.} The reference is built with the same construction on the other input the trajectory is generated from:
the Command token and the trajectory field/velocity of the ego prompt are each replaced by those of
another scene from the same pool (\emph{Command flip} and \emph{trajectory/velocity} in
\Cref{tab:easy-vs-hard-shift}). Both channels therefore receive the same intervention,
replacement by a sample from the marginal, and the comparison involves no choice of
perturbation strength.

\textbf{Measure.} The shift is the mean per-waypoint $L^2$ distance $\mathrm{Shift}(x) = \frac{1}{T} \sum_{t=1}^{T} \| y_t - \hat{y}_t \|_2,$ with the maximum per-sample shift, path-length shift, curvature shift and direction flip
recorded alongside. We run every substitution on OneVL \citep{jang2025onevl} (latent
reasoning) and on AutoVLA \citep{autovla2024} and Alpamayo-R1 \citep{alpamayo2024nvidia}
(explicit tokens), over the \ds{NAVSIM} \ds{navtest} (easy) and \ds{navhard} (hard) splits.

\begin{table}[t]
\caption{Mean trajectory shift (m) under substitution of the ego state and of the
reasoning, per model, on \ds{navtest} (\emph{test}) and \ds{navhard} (\emph{hard}). Every substitute
is the corresponding variable of another scene drawn from the same pool, so the two
channels receive the same kind of intervention. \emph{Ratio} is the strongest ego shift
divided by the $r_{\mu}$ reasoning shift, and \emph{Max shift} is the largest per-sample
shift under any substitute. $^{\dagger}$Alpamayo-R1 never sees the Command; its ego
substitution replaces the velocity field with that of another scene.}
\label{tab:easy-vs-hard-shift}
\centering\footnotesize
\setlength{\tabcolsep}{3pt}
\begin{tabular}{@{}l cc cc cc@{}}
\toprule
 & \multicolumn{2}{c}{OneVL} & \multicolumn{2}{c}{AutoVLA} & \multicolumn{2}{c}{Alpamayo-R1} \\
\cmidrule(lr){2-3} \cmidrule(lr){4-5} \cmidrule(lr){6-7}
Substitution & test & hard & test & hard & test & hard \\
\midrule
Ego & 6.55 & 9.32 & 9.451 & 8.2 & 10.67$^{\dagger}$ & 8.73$^{\dagger}$ \\
\midrule
Reasoning $\leftarrow r_{\mu}$ & \textbf{0.08} & \textbf{1.23} & 1.58 & 1.39 & 0.14 & 0.20 \\
Reasoning $\leftarrow r_{\sim p(r)}$ & 0.10 & 1.38 & 2.73 & 3.21 & 0.09 & 0.15 \\
\midrule
Ratio (ego $\div$ $r_{\mu}$) & $82\times$ & $7.6\times$ & $6.3\times$ & $5.9\times$ & $75\times$ & $44\times$ \\
Max shift & 0.73 & 27.68 & 44.47 & 46.38 & 4.74 & 6.07 \\
\bottomrule
\end{tabular}
\end{table}


\textbf{Result.} On \ds{navtest}, substituting the reasoning moves the trajectory by $0.08$ to
$0.10\,\mathrm{m}$ on OneVL and $0.09$ to $0.14\,\mathrm{m}$ on Alpamayo-R1 over an
$8\,\mathrm{s}$ horizon, below the $0.5\,\mathrm{m}$ waypoint resolution of \ds{NAVSIM}.
Substituting the ego state on the same scenes moves it by $6.55$ and $10.67\,\mathrm{m}$,
ratios of $82\times$ and $75\times$. AutoVLA, whose reasoning verbalises the Command,
reads its reasoning more, $1.58\,\mathrm{m}$ against $9.95\,\mathrm{m}$ for the ego state,
a ratio of $6.3\times$. \ds{Navhard} changes the magnitudes and leaves the ordering alone,
with ratios of $7.6\times$, $5.9\times$ and $44\times$. In every model and on both splits
the ego state is the dominant input to the trajectory and the reasoning is a residual one to
two orders of magnitude smaller. 

\textbf{Attention mass.}
At the trajectory-decoding positions the reasoning span draws less attention per token than
the uniform share, while the ego prompt and the driving command draw four to seven times
more, and the reasoning is read only at the shallow layers rather than at the depth where the
trajectory is formed. \Cref{sec:apx-attention} reports the per-span and per-layer
measurements.

\begin{figure*}[t]
\centering
\begin{minipage}[t]{0.325\textwidth}
\centering
\includegraphics[width=\textwidth]{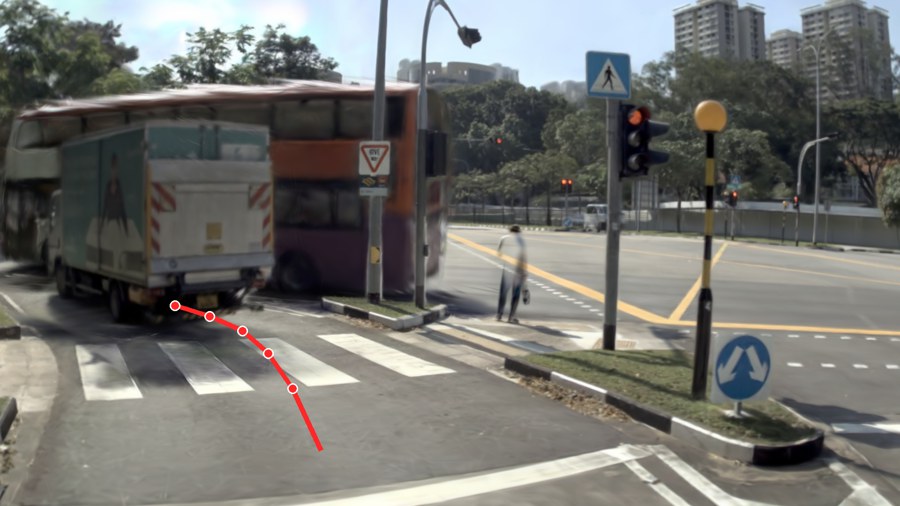}\\[2pt]
{\scriptsize\itshape ``The traffic light is red \ldots{} the pedestrian is
crossing the road \ldots{} must yield to the pedestrian and ensure they have
safely crossed.''}
\end{minipage}\hfill
\begin{minipage}[t]{0.325\textwidth}
\centering
\includegraphics[width=\textwidth]{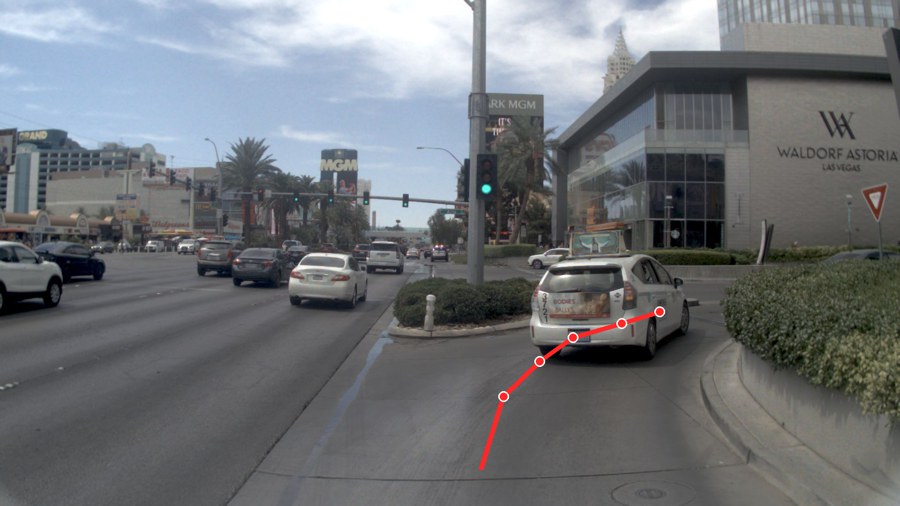}\\[2pt]
{\scriptsize\itshape ``Given the green traffic light, the steady movement of
the vehicle ahead \ldots{} move forward at a constant speed \ldots{}
maintaining a safe distance.''}
\end{minipage}\hfill
\begin{minipage}[t]{0.325\textwidth}
\centering
\includegraphics[width=\textwidth]{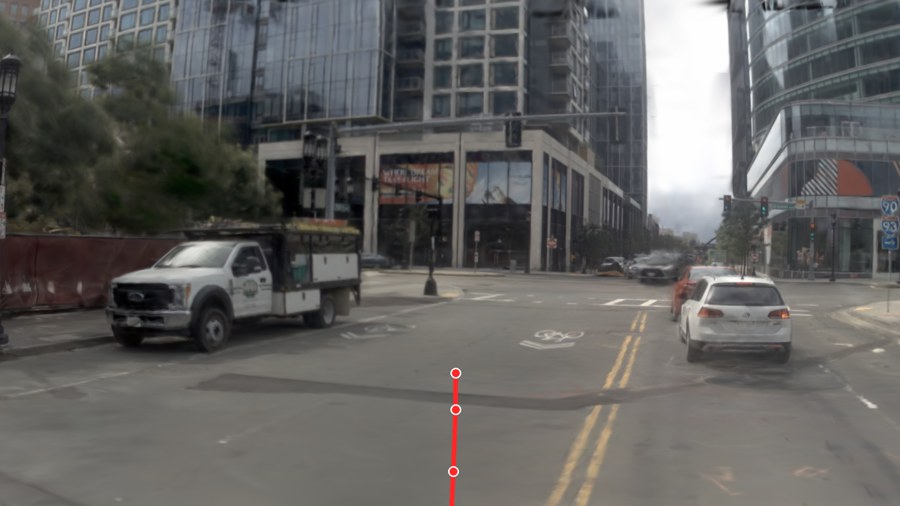}\\[2pt]
{\scriptsize\itshape ``Given the green traffic light and the need to follow
the white SUV ahead \ldots{} continue moving forward at a constant speed.''}
\end{minipage}
\caption{\textbf{Extreme driving, reasoning grounded in the scene.} The reasoning names what the trajectory must respect, and the model
violates it anyway. Three AutoVLA \ds{navhard} scenes: quoted reasoning, produced
trajectory in \textcolor{red}{red}, every named object present in the image.
\textbf{Left:} the reasoning reports the red light and the crossing pedestrian,
and the trajectory rolls forward into the crossing (EPDMS $=0.0$).
\textbf{Middle:} it names the taxi ahead and the trajectory cuts into its rear
(EPDMS $=0.0$); \textbf{right:} it says to follow the white SUV and the
trajectory creeps straight ahead instead (EPDMS $=0.44$).}
\label{fig:qual-useful}
\end{figure*}

\begin{figure*}[t]
\centering
\begin{minipage}[t]{0.325\textwidth}
\centering
\includegraphics[width=\textwidth]{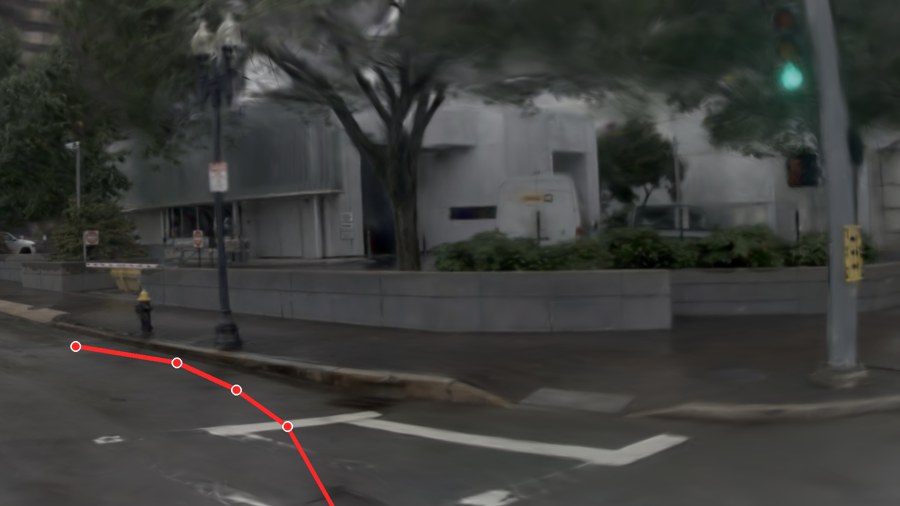}\\[2pt]
{\scriptsize\itshape ``Given the green traffic light \ldots{} maintaining a
safe distance from \textcolor{red}{the black car in front}.''}
\end{minipage}\hfill
\begin{minipage}[t]{0.325\textwidth}
\centering
\includegraphics[width=\textwidth]{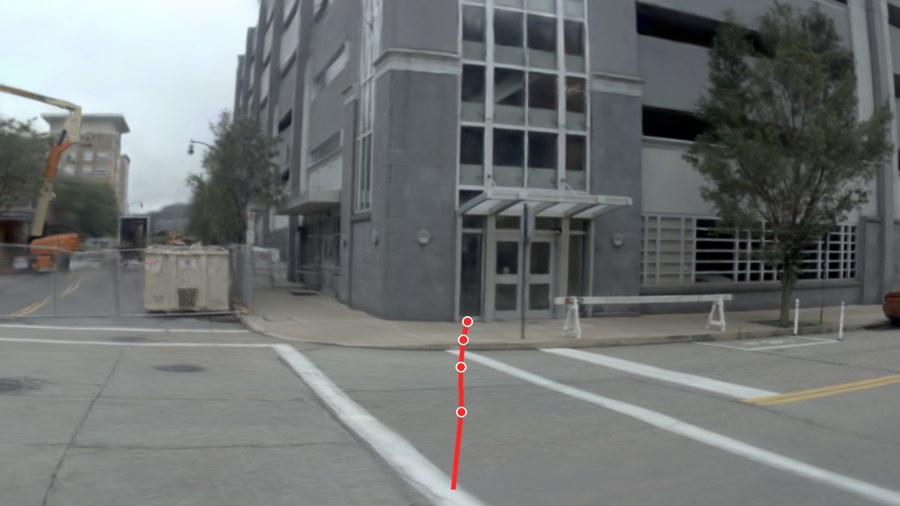}\\[2pt]
{\scriptsize\itshape ``due to the presence of \textcolor{red}{the black SUV
ahead} and the need to navigate around the traffic cone, a deceleration is
necessary.''}
\end{minipage}\hfill
\begin{minipage}[t]{0.325\textwidth}
\centering
\includegraphics[width=\textwidth]{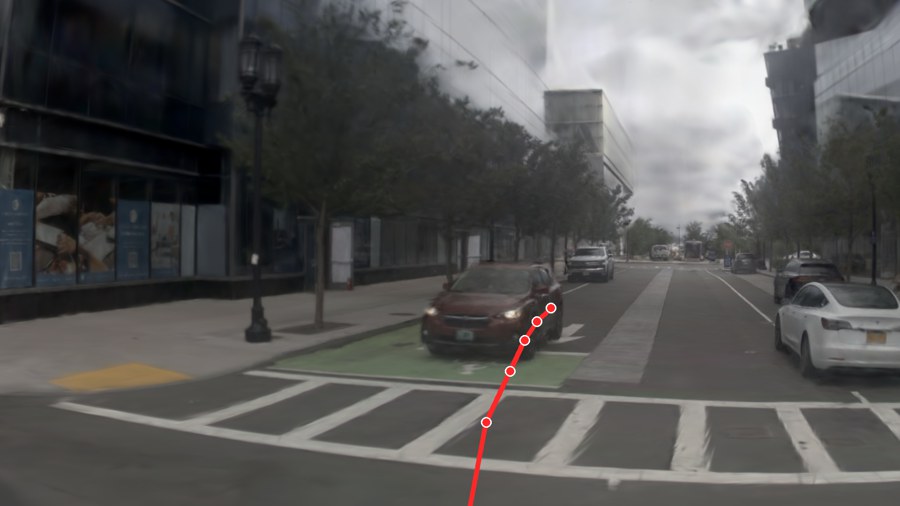}\\[2pt]
{\scriptsize\itshape ``Given \textcolor{red}{the red traffic light} and the
presence of other vehicles and \textcolor{red}{pedestrians at the
intersection} \ldots{} stop and wait.''}
\end{minipage}
\caption{\textbf{Extreme driving, hallucinated reasoning.} On the same scenes the reasoning also names objects that are not there.
The \textcolor{red}{marked} claims are absent from the frame, and the invented
object is what justifies the manoeuvre.}
\label{fig:qual-halluc}
\end{figure*}

\subsection{Reasoning on hard cases}
\label{sec:evidence-hard}
The previous section shows that the model is largely ignoring information from reasoning. This subsection investigates whether the reasoning provides useful information. We mainly investigate hard cases since reasoning should be mostly useful in these cases.

Hard cases come in two kinds and we keep them apart. \emph{Extreme driving} covers scenes
that demand a manoeuvre: avoiding a vehicle or a pedestrian, a hard left or right turn,
a reaction to something in the scene. The inputs follow the training distribution and
the required action is rare. \emph{Out-of-distribution} (OOD) covers scenes whose inputs
differ from what the model was trained on. The required action may
be ordinary and the model has not seen inputs like these. We obtain the two regimes
through the model rather than through the scene. AutoVLA is trained on \ds{NAVSIM}, so
\ds{navhard} is extreme driving for it: the inputs are familiar and the manoeuvre is rare.
Alpamayo-R1 is trained on other data and never sees \ds{NAVSIM}, so the same \ds{navhard} scenes
are out of distribution for it. We select 200 scenes from \ds{navhard} for analysis. We use AutoVLA and Alpamayo-R1 to generate the reasoning tokens. The hallucinated objects in AutoVLA are taken as the hallucination of the model in the extreme-driving case, while the hallucination of Alpamayo-R1 is taken as the OOD hallucination. The comparison therefore holds the scenes fixed and varies what the model was trained on, and the architecture varies with it, so the gap between the two rates is not attributed to the regime alone.

\textbf{Reasoning is informative on hard cases.} Figure \ref{fig:qual-useful} and \ref{fig:qual-useful-alp} (\Cref{sec:apx-qual-alp}) show that reasoning does provide helpful information for driving in both extreme driving and OOD cases, yet the model still generates the wrong actions. On these scenes the reasoning carries information the ego state does not. 48\% of
extreme-driving scenes and 62\% of OOD scenes carry a reasoning that provides good detail or a good instruction for the car to follow safely. A reasoning counts as informative when it names the object, agent or condition the manoeuvre depends on, judged by ground truth provided by Qwen3.5-VL \citep{qwen2024vl}. However, $82\%$ of the actions produced under these reasonings are not aligned with the reasoning itself. This confirms our hypothesis that the model ignores the reasoning even when the reasoning is helpful.

\textbf{Reasoning also faces hallucination.} Figure \ref{fig:qual-halluc} and \ref{fig:qual-halluc-alp} (\Cref{sec:apx-qual-alp}) show that the reasoning in hard cases is also exposed to hallucination. We score a reasoning as hallucinated when it names an object, agent or condition that
the scene does not contain. On extreme driving with AutoVLA, 70\% of the reasoning contains at least one object that does not appear in the frame, or misstates the environment structure. Under OOD with Alpamayo-R1, 30\% contains at least one object that the scene does not hold. The two rates are scored on the same traces and answer different questions, so at least $18\%$ of the extreme-driving reasoning is informative and hallucinated at the same time.


\textbf{Consequence.}
Hard cases are the scenes where the reasoning is informative, where the model ignores it,
and where it is often wrong about the scene. Forcing the model to read the reasoning therefore has to come with a check on what the reasoning says. This is the reason the
intervention in \Cref{sec:rcon} carries a safety gate.

\section{REnF: Reasoning Enforcement}
\label{sec:rcon}

\Cref{sec:perturbation} leaves the model with a reasoning variable that it generates and under-consults. REnF enforces the consultation at decoding time. To alleviate the hallucination effect of wrong reasoning, we also train a scorer, VLATS, that filters out the cases where amplifying the reasoning produces a worse trajectory.


\subsection{Inference-time Reasoning Enforcement}
\label{sec:rcon-inference}

Start from \Cref{eq:reasoning}. At decoding step $t$ the model emits
$p_\theta(y_t \mid y_{<t}, r, h)$, and \Cref{sec:evidence-easy} showed that this
distribution barely moves with $r$. We define the \emph{reasoning amplification signal}
as the factor by which the reasoning changes the probability of each token, relative to
the trajectory the model generates from the scene alone:
\begin{equation}
    \rho_t(v) = \frac{p_\theta(y_t = v \mid y_{<t}, r, h)}{p_\theta(y_t = v \mid y_{<t}, h)},
    \label{eq:rcon-ratio}
\end{equation}
which sits near one on every token when the model ignores $r$, and departs from one on
exactly the tokens whose probability the reasoning raised or lowered. REnF augments the
base conditional with this signal raised to a strength $w \geq 0$:
\begin{equation}
    \tilde{p}_\theta(y_t \mid y_{<t}, r, h) \;\propto\;
    p_\theta(y_t \mid y_{<t}, r, h)\; \rho_t(y_t)^{\,w}.
    \label{eq:rcon}
\end{equation}
The denominator of \Cref{eq:rcon-ratio} has no direct estimate inside $p_\theta$, and we
evaluate it with one forward pass under a substitute $\hat{r}$, as discussed below. Each
step therefore costs two forward passes sharing $h$ and the prefix $y_{<t}$, and the
next token is taken at the mode of $\tilde{p}_\theta$. $w = 0$ recovers base decoding. $w > 0$ moves probability
toward the tokens the reasoning argued for and away from the tokens it argued against,
which is what forcing the model to read $r$ means at the level of the sampling
distribution.

\textbf{Justification of \Cref{eq:rcon}.}
\Cref{eq:rcon} is the distribution that raises the expected reasoning signal the most while
staying close to the base conditional, and it is the unique solution of that problem. The
derivation is given in \Cref{sec:apx-justification}.

\textbf{Approximating \Cref{eq:rcon-ratio}.}
The denominator of \Cref{eq:rcon-ratio} calls for the model with the reasoning removed.
No such model exists: every training sequence of \Cref{eq:reasoning} carries a reasoning
span, so a sequence without one is outside the training distribution and the output is
undefined. We therefore keep the span, fill it with a substitute $\hat{r}$ that carries no
information about the current scene, and approximate the denominator by
\begin{equation}
    p_\theta(y_t = v \mid y_{<t}, h) \;\approx\; p_\theta(y_t = v \mid y_{<t}, \hat{r}, h).
    \label{eq:rcon-denominator}
\end{equation}
Substituting \Cref{eq:rcon-denominator} into \Cref{eq:rcon-ratio} gives the approximated
reasoning amplification signal
\begin{equation}
    \hat{\rho}_t(v) \;=\; \frac{p_\theta(y_t = v \mid y_{<t}, r, h)}{p_\theta(y_t = v \mid y_{<t}, \hat{r}, h)},
    \label{eq:rcon-ratio-hat}
\end{equation}
used in place of $\rho_t$ in \Cref{eq:rcon}.

\textbf{Choice of the substitute.}
The substitute has to be a reasoning the model could have produced, so that the
denominator of \Cref{eq:rcon-ratio-hat} is evaluated inside the training distribution.
Two constructions from \Cref{sec:evidence-easy} meet this requirement.
\textbf{Mean reasoning.} $r_{\mu} = \frac{1}{N}\sum_{i=1}^{N} r^{(i)}$ over $N$
calibration scenes replaces the
scene-specific content of $r$ by its average, so $p_\theta(y_t \mid y_{<t}, r_{\mu}, h)$
is the model's answer under an average reasoning.
\textbf{Marginal reasoning.} $r_{\sim p(r)}$, a draw from the marginal of the reasoning
across scenes, realised as the reasoning of another scene, replaces it by a reasoning that is real and unrelated to the current scene, so
$p_\theta(y_t \mid y_{<t}, r_{\sim p(r)}, h)$ is the model's answer under a reasoning it
could have produced elsewhere. Both are reasonings the model has produced, so the
denominator stays inside the training distribution. A reasoning produced from a black
image fails this requirement, since the image itself is an input the model never saw,
and we exclude it. \Cref{sec:apx-substitute} compares the substitutes empirically.

\subsection{Safety gate}
\label{sec:rcon-gate}

REnF amplifies whatever the reasoning says, and \Cref{sec:evidence-hard} shows the
reasoning faces the hallucination problem frequently, so the amplified trajectory needs checking before it
is emitted. Let $g(\cdot)$ be a scalar safety score, higher is safer. The gate emits the
REnF trajectory when
\begin{equation}
    g(y_{\mathrm{REnF}}) \;\geq\; g(y_{\mathrm{base}}) - \tau,
    \label{eq:gate}
\end{equation}
and the base trajectory otherwise. Regarding $g$ function, \ds{NavSIM}~\cite{dauner2024navsim} offers two candidates, and neither fits our
setting. PDM-closed~\cite{dauner2023pdm} is a privileged scorer: it reads the
map, the lane graph and the coordinates of the other agents, so it cannot be
run where these annotations are not available. GTRS~\cite{li2025gtrs} drops the
privileged inputs, but it is trained to rank the $8{,}192$ trajectories of its
own vocabulary. A trajectory produced by a VLA is out of distribution for it,
so the candidates the gate has to compare are precisely the ones it scores
worst. It is also tied to \ds{NavSIM}, in its inputs and in the metric it
regresses. We therefore train our own scorer, the VLA Trajectory Scorer
(VLATS).

\subsubsection*{VLATS: VLA Trajectory Scorer}
\label{sec:method-gate-training}

\textbf{Scorer.} VLATS is initialised from GTRS and keeps its architecture: a
frozen image backbone and a transformer head that scores a set of candidate
trajectories from the cameras alone. For each candidate $y$ the head predicts
the EPDMS sub-scores $\sigma_k(y) \in [0,1]$ that a simulator would assign to
it, and $g$ aggregates them the way EPDMS does,
\begin{equation}
\begin{split}
  g(y) &= \sigma_{\mathrm{TLC}}\,\sigma_{\mathrm{NC}}\,\sigma_{\mathrm{DAC}}\,\sigma_{\mathrm{DDC}} \\
       &\quad\times \tfrac{1}{12}\big(5\,\sigma_{\mathrm{TTC}} + 5\,\sigma_{\mathrm{EP}} + 2\,\sigma_{\mathrm{LK}}\big),
\end{split}
\label{eq:vlats-score}
\end{equation}
where the four multiplicative terms are no at-fault collision (NC),
drivable-area (DAC), driving-direction (DDC) and traffic-light (TLC)
compliance, and the weighted terms are time-to-collision (TTC), ego progress
(EP) and lane keeping (LK). Only the head is fine-tuned.

\textbf{Training on VLA trajectories.} VLATS is trained on the union of GTRS \cite{li2025gtrs} vocabulary and
trajectories sampled from the VLA, both base and REnF. Every sampled
trajectory is labelled by the same PDM simulator that labelled the vocabulary,
so the two sources share one supervision, and the GTRS loss
$\mathcal{L}_{\mathrm{GTRS}}$ is applied unchanged to the union.

\textbf{Pairwise loss.} The gate of \Cref{eq:gate} does not use the value of
$g$, only the order it gives to two candidates of the same scene.
$\mathcal{L}_{\mathrm{GTRS}}$ supervises each trajectory separately and never
asks for this order, so we train it directly. For every scene we take the set
$\mathcal{P}$ of base/REnF pairs whose simulated EPDMS differ by at least
$0.05$ and minimise
\begin{equation}
\begin{split}
  \mathcal{L}_{\mathrm{pair}} &= \frac{1}{|\mathcal{P}|}\sum_{(i,j)\in\mathcal{P}}
  \operatorname{softplus}\!\big(-z_{ij}\, s\,(g(y_i) - g(y_j))\big), \\
  z_{ij} &= \operatorname{sign}(\mathrm{EPDMS}_i - \mathrm{EPDMS}_j),
\end{split}
\label{eq:gate-pair-loss}
\end{equation}
with scale $s = 20$. The final objective is
$\mathcal{L}_{\mathrm{GTRS}} + \lambda\,\mathcal{L}_{\mathrm{pair}}$ with
$\lambda = 5$. The pairwise term has no metric target, so the heads keep their
meaning; it only asks $g$ to order two candidates the way the simulator does.

\section{Experimental Results}
\label{sec:results}

\subsection{Setup}
\label{sec:results-setup}

\textbf{Models.}
We evaluate four checkpoints that between them cover the reasoning styles in use today.
OneVL \citep{jang2025onevl} carries two latent channels, a latent world-model channel that
predicts future visual state (\emph{vis}) and a latent CoT channel (\emph{txt}), and we
report them as separate settings. AutoVLA \citep{autovla2024} writes an explicit text chain
of thought before the trajectory. Alpamayo-R1 \citep{alpamayo2024nvidia} writes a chain of
causation (CoC), and Alpamayo~1.5 keeps that chain and adds reinforcement-learning-enhanced
reasoning, so the pair varies the reasoning training inside one architecture. The four
therefore span latent world-model reasoning, latent CoT, explicit CoT and CoC
reasoning.

\textbf{Datasets.}
\ds{NAVSIM~v2} \citep{dauner2024navsim,cao2025pseudosim} supplies two splits. \ds{Navtest} is the everyday driving
distribution and is scored with PDMS. \ds{Navhard}, officially navhard-two-stage, is the hard split, $450$ original
scenes anchoring $5{,}462$ synthetic continuations, scored with EPDMS under reactive
traffic. \ds{Waymo~E2E} \citep{xu2025wode2e} supplies a third evaluation, scored with
the rater-feedback score RFS. The training data differs per model: OneVL is trained on
\ds{NAVSIM}, AutoVLA on \ds{Waymo} and \ds{nuScenes} \citep{caesar2020nuscenes}, and Alpamayo on neither.

\textbf{Extreme driving and OOD.}
The claims of this paper are about two settings, and we keep them on separate axes
(\Cref{tab:navtest,tab:navhard,tab:waymo}). \emph{Extreme driving} is a curated hard-manoeuvre or long-tail
split, \ds{navhard} and \ds{Waymo~E2E}, against the everyday distribution of \ds{navtest}. \emph{OOD} is
an evaluation whose distribution differs from what the model was trained on, so \ds{navhard} is
extreme driving for OneVL and out of distribution for Alpamayo, and \ds{Waymo} is in
distribution for AutoVLA. 

\textbf{Protocol.}
We report the official \ds{NAVSIM~v2} \emph{\ds{navhard}} EPDMS under reactive traffic and
the \ds{NAVSIM~v1} \emph{\ds{navtest}} PDMS. VLATS
(\Cref{sec:rcon-gate}) is the gate in all main results; 

\subsection{Main results}
\label{sec:results-main}

\begin{table}[t]
\caption{Normal driving: \ds{navtest} (PDMS $\times 100$, $\uparrow$). The \emph{base}
columns are a single trajectory without a gate, from the baseline model or
from REnF. \emph{Rollout + VLATS} draws two trajectories from the baseline
model and lets VLATS choose between them; \emph{REnF + VLATS} gates the enforced trajectory
against the base one with VLATS. \ds{Navtest} is in distribution for OneVL, which is
trained on \ds{NAVSIM}, and out of distribution for the two Alpamayo
models. Bold marks the best value in each row. The \ourhl{shaded} column is our proposal.}
\label{tab:navtest}
\centering\small
\setlength{\tabcolsep}{3pt}
\begin{tabular}{@{}l cc c>{\columncolor{ourbg}[\tabcolsep][0pt]}c@{}}
\toprule
 & \multicolumn{2}{c}{Baseline} & \multicolumn{2}{c}{REnF} \\
\cmidrule(lr){2-3} \cmidrule(lr){4-5}
Model & base & rollout + VLATS & base & + VLATS \\
\midrule
OneVL        & 85.41          & 85.44 & 81.23 & \textbf{85.70} \\
AutoVLA      & \textbf{83.38} & 83.42 & 82.31 & 81.19          \\
Alpamayo-R1  & 52.27          & 52.91 & 51.22 & \textbf{54.05} \\
Alpamayo~1.5 & 67.72          & 68.03 & 66.21 & \textbf{69.90} \\
\bottomrule
\end{tabular}
\end{table}

\begin{table}[t]
\caption{Extreme driving: \ds{navhard} (EPDMS $\times 100$, $\uparrow$), with
the columns of \Cref{tab:navtest}. \ds{Navhard} is a curated hard-manoeuvre split, so
it is extreme driving for every model; it is also out of distribution for
 the two Alpamayo models. Bold marks the best value in each row. The \ourhl{shaded} column is our proposal.}
\label{tab:navhard}
\centering\small
\setlength{\tabcolsep}{3pt}
\begin{tabular}{@{}l cc c>{\columncolor{ourbg}[\tabcolsep][0pt]}c@{}}
\toprule
 & \multicolumn{2}{c}{Baseline} & \multicolumn{2}{c}{REnF} \\
\cmidrule(lr){2-3} \cmidrule(lr){4-5}
Model & base & rollout + VLATS & base & + VLATS \\
\midrule
OneVL        & 22.87 & 24.21 & 21.48 & \textbf{26.60} \\
AutoVLA & 15.44 & 14.22 & 6.38 & \textbf{17.34} \\
Alpamayo-R1  & 11.11 & 11.82 & 8.37  & \textbf{14.08} \\
Alpamayo~1.5 & 13.51 & 12.51 & 13.20    & \textbf{18.32} \\
\bottomrule
\end{tabular}
\end{table}

\begin{table}[t]
\caption{\ds{Waymo~E2E} (RFS, $\uparrow$), with the columns
of \Cref{tab:navtest}. \ds{Waymo~E2E} is an extreme-driving split for every model; it
is in distribution for AutoVLA, which is trained on \ds{Waymo}, and out of
distribution for OneVL and the two Alpamayo models. Bold marks the best value in
each row. The \ourhl{shaded} column is our proposal.}
\label{tab:waymo}
\centering\small
\setlength{\tabcolsep}{3pt}
\begin{tabular}{@{}l cc c>{\columncolor{ourbg}[\tabcolsep][0pt]}c@{}}
\toprule
 & \multicolumn{2}{c}{Baseline} & \multicolumn{2}{c}{REnF} \\
\cmidrule(lr){2-3} \cmidrule(lr){4-5}
Model & base & rollout + VLATS & base & + VLATS \\
\midrule
OneVL        & 7.17          & 7.18 & 7.17 & \textbf{7.23} \\
AutoVLA      & 6.26          & 6.56 & 6.55 & \textbf{6.65} \\
Alpamayo-R1  & 7.25 & 7.21 & 7.29 & \textbf{7.36}          \\
Alpamayo~1.5 & 7.02          & 7.27 & 6.96 & \textbf{7.49} \\
\bottomrule
\end{tabular}
\end{table}


\textbf{Normal driving.}
On the everyday distribution there is little for REnF to add. On \ds{navtest}, OneVL, the one
model trained on \ds{NAVSIM}, moves from $85.41$ to $85.70$ PDMS, a change of $+0.3\%$, and
AutoVLA loses $2.6\%$ (\Cref{tab:navtest}). This is what \Cref{sec:perturbation}
predicts: most scenes are straight driving, the ego state already determines the
trajectory, and amplifying the reasoning has nothing to correct.

\textbf{Out-of-distribution.}
The gain appears once the evaluation distribution differs from what the model was trained
on. \ds{Navtest} is out of distribution for Alpamayo-R1 and Alpamayo~1.5, which gain $+3.4\%$
and $+3.2\%$ on the same split where OneVL gains $+0.3\%$, and every OOD row of
\Cref{tab:navtest,tab:navhard,tab:waymo} improves except AutoVLA on \ds{navtest}. Unfamiliar inputs are the
first condition under which the reasoning carries information the ego state does not.

\textbf{Extreme driving.}
The largest gains are on the curated hard split, and they hold for every model we run. On
\ds{navhard}, EPDMS rises from $22.87$ to $26.60$ on OneVL, from $15.44$ to
$17.34$ on AutoVLA, from $11.11$ to $14.08$ on Alpamayo-R1 and from $13.51$ to $18.32$
on Alpamayo~1.5, gains of $12\%$ to $36\%$ relative, which takes OneVL from a
TransFuser-level \citep{chitta2022transfuser} $22.9$ to $26.60$ EPDMS,  and
DiffusionDrive \citep{liao2025diffusiondrive} (\Cref{tab:results,tab:navhard,tab:baselines}).
A rare manoeuvre is the second condition, and it is the stronger one: the reasoning names
what the trajectory must respect, and REnF is what makes the trajectory respect it. 

\textbf{The gate alone versus enforcement.}
A fair objection is that the gate, not the enforcement, does the work: give VLATS
two candidates and it should already pick a better one. We test this directly. At
inference we draw two trajectories from the base distribution, nucleus samples \citep{holtzman2020nucleus} at
temperature $1.0$ and top-$p$ $0.95$, and let VLATS choose between them, against
one enforced candidate gated by VLATS. \Cref{tab:navhard} reports both on the
four models (\emph{rollout + VLATS} and \emph{REnF + VLATS}). Two undirected candidates
move the score by about one point in either direction, up on OneVL and Alpamayo-R1 and down
on AutoVLA and Alpamayo~1.5, while the enforced candidate is ahead of them on every model,
so the gain belongs to the enforcement and not to the gate alone. 


\textbf{Roll-out settings}
The second question is how the two pools compare once the budget grows. We run best-of-$N$
on OneVL under the same VLATS gate, where every pool contains the base trajectory and the
remaining $N{-}1$ candidates are nucleus samples drawn either from the base distribution or
from the REnF at the same $w$. At $N{=}4$, the REnF pool dominates at every matched budget,
$29.08$ against $25.97$ and $30.66$ against $28.86$ at $N{=}8$ (\Cref{tab:bon}), and the base pool needs
eight candidates to pass what one enforced candidate already delivers. The gate scores
candidates on components of the evaluation metric, so absolute numbers inflate with $N$ for
both pools, and the meaningful reading is the gap at matched $N$. With rollout settings, the REnF with VLATS combined beat most of the baselines significantly, and reach slightly better than MindDrive without any training. The figure obtained by GuideFlow is from the rollout of 256 candidate which are much larger than 8 trajectories of REnF (\cref{tab:baselines}).

\begin{table}[t]
\caption{REnF on roll-out setting on \ds{navhard} (EPDMS $\times 100$, reactive, stock
scorer, VLATS gate). * means baseline numbers are taken from the cited papers. \emph{Rollouts}
is the number of candidate trajectories the gate chooses from: 1 is the greedy trajectory
of the base model, and 2 is the base trajectory plus one REnF trajectory.  \ourhl{Shaded} rows are our proposal.}
\label{tab:baselines}
\label{tab:bon}
\centering\small
\begin{tabular}{l cc}
\toprule
Method & Rollouts & EPDMS \\
\midrule
\multicolumn{3}{l}{\emph{Other baselines}} \\
LTF* \citep{dauner2024navsim,li2025gtrs} & 1 & 23.10 \\
DiffusionDrive* \citep{liao2025diffusiondrive} & 1 & 26.00 \\
Senna* \citep{jiang2024senna} & 1 & 27.20 \\
GTRS-DP* \citep{li2025gtrs} & -- &  23.8 \\
GuideFlow* \citep{liu2026guideflowconstraintguidedflowmatching} & 256 & 43 \\
MindDrive* \citep{sun2025minddriveallinoneframeworkbridging} & 1 & 30.5 \\
\midrule
\multicolumn{3}{l}{\emph{AutoVLA} \citep{autovla2024}} \\
AutoVLA (base model) & 1 & 15.44 \\
\rowcolor{ourbg} \textbf{AutoVLA + REnF (ours)} & 2 & \textbf{17.34} \\
\midrule
\multicolumn{3}{l}{\emph{Alpamayo-R1} \citep{alpamayo2024nvidia}} \\
Alpamayo-R1 (base model) & 1 & 11.11 \\
\rowcolor{ourbg} \textbf{Alpamayo-R1 + REnF (ours)} & 2 & \textbf{14.08} \\
Alpamayo~1.5 (base model) & 1 & 13.51 \\
\rowcolor{ourbg} \textbf{Alpamayo~1.5 + REnF (ours)} & 2 & \textbf{18.32} \\
\midrule
\multicolumn{3}{l}{\emph{OneVL} \citep{jang2025onevl}} \\
OneVL (base model) & 1 & 22.87 \\
\rowcolor{ourbg} \textbf{OneVL + REnF (ours)} & 2 & \textbf{26.60} \\

\midrule
\multicolumn{3}{l}{\emph{OneVL with more rollouts}} \\
OneVL (base model) & 4 & 25.97 \\
OneVL (base model) & 8 & 28.86 \\
\rowcolor{ourbg} \textbf{OneVL + REnF (ours)} & 4 & \textbf{29.08} \\
\rowcolor{ourbg} \textbf{OneVL + REnF (ours)} & 8 & \textbf{30.66} \\
\bottomrule
\end{tabular}
\end{table}

\subsection{Ablation}
\label{sec:results-ablation}

\textbf{Choice of the gate.}
\Cref{tab:gates} compares VLATS with PDM-closed and the two released GTRS scorers
as the gate for the same REnF trajectories. VLATS is the best camera-only gate on every
model and stays within one point of the privileged PDM-closed gate. More details in \Cref{sec:apx-gate}.

\begin{table}[t]
\caption{\ds{navhard} EPDMS ($\times 100$, $\uparrow$) of
REnF gated by each scorer. PDM-closed~\cite{dauner2023pdm} is privileged: it
reads the map and the other agents. The VLATS row
repeats the \emph{REnF + VLATS} column of \Cref{tab:navhard}. AR1 and AR1.5 are
Alpamayo-R1 and Alpamayo~1.5. The \ourhl{shaded} row is our proposal.}
\label{tab:gates}
\centering\small
\setlength{\tabcolsep}{3pt}
\begin{tabular}{l c cccc}
\toprule
Gate & Priv. & OneVL & AutoVLA & AR1 & AR1.5 \\
\midrule
PDM-closed   & yes & 27.51 & 17.81 & 14.08 & 18.25 \\
\midrule
GTRS-Dense   & no  & 25.11 & 17.27 & 13.27 & 14.32 \\
GTRS-Aug     & no  & 25.30 & 16.87 & 13.32 & 15.81 \\
\rowcolor{ourbg} VLATS (ours) & no & 26.60 & 17.34 & 14.08 & 18.32 \\
\bottomrule
\end{tabular}
\end{table}

\textbf{Where the gains and the failures live.}
We take the per-scene EPDMS over all $5{,}912$ \ds{navhard} scenes and label every scene by its
outcome, a rescue of a failing base trajectory, a break of a good base trajectory, or no change, then read
the trajectory statistics and the gate's revert decisions within each group. The score is
near-binary, so the gains are discrete rescues and the failures are decimetre-scale
perturbations across a hard boundary, and the gate removes most of the second group
(\Cref{tab:scenarios} in \Cref{sec:apx-gate}).

\textbf{Does the trajectory obey the reasoning?}
We parse every base reasoning into a driving directive and classify the trajectory produced
under the base, enforced and gated conditions with the same manoeuvre rules, then compare
agreement within strata of the initial speed. Agreement rises under enforcement and again
under the gate, and the speed change is monotone in what the reasoning asks for inside
every stratum (\Cref{sec:apx-alignment}).

\textbf{Running time.}
Three decoding streams do not cost three decodes, because they read the same prefix and run
as one batched forward of size three, so the number of sequential steps stays at $T$. The
measured overhead ranges from $0.1\%$ on AutoVLA to $29.5\%$ on Alpamayo-R1
(\Cref{sec:apx-runtime}).

\section{Conclusion}
Reasoning tokens in vision-language-action driving
models are generated and then under-consulted in favour of the ego state when the trajectory is produced, on the easy scenes that dominate aggregate metrics and on hard scenes alike. REnF lifts
this observation into a training-and-inference recipe: pair a base
forward with a null reasoning-token forward and amplify  reasoning consultation during action generation. To avoid hallucinated effects, VLATS is also proposed as a scorer with pairwise training loss to work with VLAs trajectories. Both of the schemes are evaluated on different reasoning schemes CoT, CoC, latent CoC and latent Worldmodel.

\clearpage
\section*{LLM Usage Statement}
LLM-based assistants were used to help implement and debug the research code and the
evaluation harness, and to copy-edit and shorten the manuscript. All experiments were
configured and run by the authors, all reported numbers come from those runs, and all
technical claims and their interpretation are the authors'. Citations were verified
against the original sources. The authors are fully responsible for the submission.
{
    \small
    \bibliographystyle{ieeenat_fullname}
    \bibliography{main}

@String(CVPR= {IEEE Conf. Comput. Vis. Pattern Recog.})

@String(ICCV= {Int. Conf. Comput. Vis.})

@String(ECCV= {Eur. Conf. Comput. Vis.})

@String(ICLR = {Int. Conf. Learn. Represent.})

@String(CVPR  = {CVPR})

@String(ICCV  = {ICCV})

@String(ECCV  = {ECCV})

@String(ICLR  = {ICLR})

@inproceedings{wei2022chain,
  title={Chain-of-thought prompting elicits reasoning in large language models},
  author={Wei, Jason and Wang, Xuezhi and Schuurmans, Dale and Bosma, Maarten and Ichter, Brian and Xia, Fei and Chi, Ed H. and Le, Quoc V. and Zhou, Denny},
  booktitle={Advances in Neural Information Processing Systems (NeurIPS)},
  year={2022}
}

@inproceedings{wang2023self-consistency,
  title={Self-consistency improves chain-of-thought reasoning in language models},
  author={Wang, Xuezhi and Wei, Jason and Schuurmans, Dale and Le, Quoc V. and Chi, Ed H. and Narang, Sharan and Chowdhery, Aakanksha and Zhou, Denny},
  booktitle={International Conference on Learning Representations (ICLR)},
  year={2023}
}

@inproceedings{kojima2022zero,
  title={Large language models are zero-shot reasoners},
  author={Kojima, Takeshi and Gu, Shixiang Shane and Reid, Machel and Matsuo, Yutaka and Iwasawa, Yusuke},
  booktitle={Advances in Neural Information Processing Systems (NeurIPS)},
  year={2022}
}

@inproceedings{yao2023tree,
  title={Tree of thoughts: deliberate problem solving with large language models},
  author={Yao, Shunyu and Yu, Dian and Zhao, Jeffrey and Shafran, Izhak and Griffiths, Thomas L. and Cao, Yuan and Narasimhan, Karthik},
  booktitle={Advances in Neural Information Processing Systems (NeurIPS)},
  year={2023}
}

@article{coconut2024deepseek,
  title={Training large language models to reason in a continuous latent space},
  author={Hao, Shibo and Sukhbaatar, Sainbayar and Su, DiJia and Li, Xian and Hu, Zhiting and Weston, Jason and Tian, Yuandong},
  journal={arXiv preprint arXiv:2412.06769},
  year={2024}
}

@article{goyal2023speculative,
  title={Think before you speak: training language models with pause tokens},
  author={Goyal, Sachin and Ji, Ziwei and Rawat, Ankit Singh and Menon, Aditya Krishna and Kumar, Sanjiv and Nagarajan, Vaishnavh},
  journal={arXiv preprint arXiv:2310.02226},
  year={2023}
}

@article{qwen2024vl,
  title   = {{Qwen3-VL} Technical Report},
  author  = {{Qwen Team}},
  journal = {arXiv preprint arXiv:2511.21631},
  year    = {2025}
}

@article{jang2025onevl,
  title={{Xiaomi OneVL}: one-step latent reasoning and planning with vision--language explanation},
  author={Lu, Jinghui and Guan, Jiayi and Huang, Zhijian and Li, Jinlong and Li, Guang and Kong, Lingdong and Li, Yingyan and Wang, Han and Xu, Shaoqing and Luo, Yuechen and Li, Fang and Dang, Chenxu and Wang, Junli and Xu, Tao and Wu, Jing and Wu, Jianhua and Hao, Xiaoshuai and Zhang, Wen and Jiang, Tianyi and Zhang, Lingfeng and Zhou, Lei and Tang, Yingbo and Wang, Jie and Gao, Yinfeng and Bu, Xizhou and Tian, Haochen and Qiu, Yihang and Jia, Feiyang and Liu, Lin and Ge, Yigu and Li, Hanbing and Shen, Yuannan and Cui, Jianwei and Xie, Hongwei and Wang, Bing and Sun, Haiyang and Zhao, Jingwei and Huang, Jiahui and Liu, Pei and Zhu, Zeyu and Jiang, Yuncheng and Guo, Zibin and Gong, Chuhong and Leng, Hanchao and Ma, Kun and Wang, Naiyan and Chen, Guang and Yang, Kuiyuan and Ye, Hangjun and Chen, Long},
  journal={Technical report, Xiaomi, arXiv:2604.18486},
  year={2026}
}

@misc{onevl2025xiaomi,
  title={{OneVL}\_{AlpamayoR1}: released weights and inference code},
  author={{Xiaomi Research}},
  howpublished={HuggingFace collection: xiaomi-research/onevl-models},
  year={2026}
}

@article{alpamayo2024nvidia,
  title={{Alpamayo-R1}: bridging reasoning and action prediction for generalizable autonomous driving in the long tail},
  author={Wang, Yan and Luo, Wenjie and Bai, Junjie and Cao, Yulong and Che, Tong and Chen, Ke and Chen, Yuxiao and Diamond, Jenna and Ding, Yifan and Ding, Wenhao and Feng, Liang and Heinrich, Greg and Huang, Jack and Karkus, Peter and Li, Boyi and Li, Pinyi and Lin, Tsung-Yi and Liu, Dongran and Liu, Ming-Yu and Liu, Langechuan and Liu, Zhijian and Lu, Jason and Mao, Yunxiang and Molchanov, Pavlo and Pavao, Lindsey and Peng, Zhenghao and Ranzinger, Mike and Schmerling, Ed and Shen, Shida and Shi, Yunfei and Tariq, Sarah and Tian, Ran and Wekel, Tilman and Weng, Xinshuo and Xiao, Tianjun and Yang, Eric and Yang, Xiaodong and You, Yurong and Zeng, Xiaohui and Zhang, Wenyuan and Ivanovic, Boris and Pavone, Marco},
  journal={Technical report, NVIDIA, arXiv:2511.00088},
  year={2025}
}

@inproceedings{autovla2024,
  title={{AutoVLA}: a vision--language--action model for end-to-end autonomous driving with adaptive reasoning and reinforcement fine-tuning},
  author={Zhou, Zewei and Cai, Tianhui and Zhao, Seth Z. and Zhang, Yun and Huang, Zhiyu and Zhou, Bolei and Ma, Jiaqi},
  booktitle={Advances in Neural Information Processing Systems (NeurIPS)},
  note={arXiv:2506.13757},
  year={2025}
}

@inproceedings{sima2024drivelm,
  title={{DriveLM}: driving with graph visual question answering},
  author={Sima, Chonghao and Renz, Katrin and Chitta, Kashyap and Chen, Li and Zhang, Hanxue and Xie, Chengen and Bei{\ss}wenger, Jens and Luo, Ping and Geiger, Andreas and Li, Hongyang},
  booktitle={European Conference on Computer Vision (ECCV)},
  year={2024}
}

@article{openemma2024xiaomi,
  title={{OpenEMMA}: open-source end-to-end multimodal model for autonomous driving},
  author={Xing, Shuo and Qian, Chengyuan and Wang, Yuping and Hua, Hongyuan and Tian, Kexin and Zhou, Yang and Tu, Zhengzhong},
  journal={arXiv preprint arXiv:2412.15208},
  year={2024}
}

@article{drivemlm2024,
  title={{DriveMLM}: aligning multi-modal large language models with behavior planning states for autonomous driving},
  author={Wang, Wenhai and Xie, Jiangwei and Hu, ChuanYang and Zou, Haoming and Fan, Jianan and Tong, Wenwen and Wen, Yang and Wu, Silei and Deng, Hanming and Li, Zhiqi and Tian, Hao and Lu, Lewei and Zhu, Xizhou and Wang, Xiaogang and Qiao, Yu and Dai, Jifeng},
  journal={arXiv preprint arXiv:2312.09245},
  year={2023}
}

@article{xu2024drivegpt4,
  title={{DriveGPT4}: interpretable end-to-end autonomous driving via large language model},
  author={Xu, Zhenhua and Zhang, Yujia and Xie, Enze and Zhao, Zhen and Guo, Yong and Wong, Kwan-Yee K. and Li, Zhenguo and Zhao, Hengshuang},
  journal={IEEE Robotics and Automation Letters},
  year={2024}
}

@inproceedings{nord2024noreasoning,
  title={{NoRD}: a data-efficient vision--language--action model that drives without reasoning},
  author={Rawal, Ishaan and Gupta, Shubh and Hu, Yihan and Zhan, Wei},
  booktitle={IEEE/CVF Conference on Computer Vision and Pattern Recognition (CVPR)},
  note={arXiv:2602.21172},
  year={2026}
}

@inproceedings{stechly2023chain,
  title     = {Chain of Thoughtlessness? An Analysis of {CoT} in Planning},
  author    = {Stechly, Kaya and Valmeekam, Karthik and Kambhampati, Subbarao},
  booktitle = {Advances in Neural Information Processing Systems (NeurIPS)},
  year      = {2024},
  note      = {arXiv:2405.04776}
}

@inproceedings{turpin2023language,
  title={Language models don't always say what they think: unfaithful explanations in chain-of-thought prompting},
  author={Turpin, Miles and Michael, Julian and Perez, Ethan and Bowman, Samuel R.},
  booktitle={Advances in Neural Information Processing Systems (NeurIPS)},
  year={2023}
}

@article{hu2023gaia,
  title={{GAIA-1}: a generative world model for autonomous driving},
  author={Hu, Anthony and Russell, Lloyd and Yeo, Hudson and Murez, Zak and Fedoseev, George and Kendall, Alex and Shotton, Jamie and Corrado, Gianluca},
  journal={arXiv preprint arXiv:2309.17080},
  year={2023}
}

@article{cosmos2024nvidia,
  title={{Cosmos} world foundation model platform for physical {AI}},
  author={{NVIDIA}},
  journal={Technical report, NVIDIA, arXiv:2501.03575},
  year={2025}
}

@inproceedings{dreamvla2024,
  title={{DreamVLA}: a vision--language--action model dreamed with comprehensive world knowledge},
  author={Zhang, Wenyao and Liu, Hongsi and Qi, Zekun and Wang, Yunnan and Yu, Xinqiang and Zhang, Jiazhao and Dong, Runpei and He, Jiawei and Lu, Fan and Wang, He and Zhang, Zhizheng and Yi, Li and Zeng, Wenjun and Jin, Xin},
  booktitle={Advances in Neural Information Processing Systems (NeurIPS)},
  note={arXiv:2507.04447; robot manipulation, not driving},
  year={2025}
}

@inproceedings{dauner2024navsim,
  title={{NAVSIM}: data-driven non-reactive autonomous vehicle simulation and benchmarking},
  author={Dauner, Daniel and Hallgarten, Marcel and Li, Tianyu and Weng, Xinshuo and Huang, Zhiyu and Yang, Zetong and Li, Hongyang and Gilitschenski, Igor and Ivanovic, Boris and Pavone, Marco and Geiger, Andreas and Chitta, Kashyap},
  booktitle={Advances in Neural Information Processing Systems (NeurIPS), Datasets and Benchmarks Track},
  note={arXiv:2406.15349},
  year={2024}
}

@inproceedings{caesar2020nuscenes,
  title={{nuScenes}: a multimodal dataset for autonomous driving},
  author={Caesar, Holger and Bankiti, Varun and Lang, Alex H. and Vora, Sourabh and Liong, Venice Erin and Xu, Qiang and Krishnan, Anush and Pan, Yu and Baldan, Giancarlo and Beijbom, Oscar},
  booktitle={IEEE/CVF Conference on Computer Vision and Pattern Recognition (CVPR)},
  year={2020}
}

@inproceedings{hu2023uniad,
  title={Planning-oriented autonomous driving},
  author={Hu, Yihan and Yang, Jiazhi and Chen, Li and Li, Keyu and Sima, Chonghao and Zhu, Xizhou and Chai, Siqi and Du, Senyao and Lin, Tianwei and Wang, Wenhai and Lu, Lewei and Jia, Xiaosong and Liu, Qiang and Dai, Jifeng and Qiao, Yu and Li, Hongyang},
  booktitle={IEEE/CVF Conference on Computer Vision and Pattern Recognition (CVPR)},
  year={2023}
}

@inproceedings{jiang2023vad,
  title={{VAD}: vectorized scene representation for efficient autonomous driving},
  author={Jiang, Bo and Chen, Shaoyu and Xu, Qing and Liao, Bencheng and Chen, Jiajie and Zhou, Helong and Zhang, Qian and Liu, Wenyu and Huang, Chang and Wang, Xinggang},
  booktitle={IEEE/CVF International Conference on Computer Vision (ICCV)},
  year={2023}
}

@inproceedings{meng2022locating,
  title={Locating and editing factual associations in {GPT}},
  author={Meng, Kevin and Bau, David and Andonian, Alex and Belinkov, Yonatan},
  booktitle={Advances in Neural Information Processing Systems (NeurIPS)},
  year={2022}
}

@inproceedings{geiger2021causal,
  title={Causal abstractions of neural networks},
  author={Geiger, Atticus and Lu, Hanson and Icard, Thomas and Potts, Christopher},
  booktitle={Advances in Neural Information Processing Systems (NeurIPS)},
  year={2021}
}

@article{vig2020investigating,
  title={Investigating gender bias in language models using causal mediation analysis},
  author={Vig, Jesse and Gehrmann, Sebastian and Belinkov, Yonatan and Qian, Sharon and Nevo, Daniel and Singer, Yaron and Shieber, Stuart M.},
  journal={Advances in Neural Information Processing Systems (NeurIPS)},
  year={2020}
}

@inproceedings{dauner2023pdm,
  title={Parting with Misconceptions about Learning-based Vehicle Motion Planning},
  author={Dauner, Daniel and Hallgarten, Marcel and Geiger, Andreas and Chitta, Kashyap},
  booktitle={Conference on Robot Learning (CoRL)},
  year={2023}
}

@article{chitta2022transfuser,
  title={TransFuser: Imitation with Transformer-Based Sensor Fusion for Autonomous Driving},
  author={Chitta, Kashyap and Prakash, Aditya and Jaeger, Bernhard and Yu, Zehao and Renz, Katrin and Geiger, Andreas},
  journal={IEEE TPAMI},
  year={2022}
}

@inproceedings{liao2025diffusiondrive,
  title={DiffusionDrive: Truncated Diffusion Model for End-to-End Autonomous Driving},
  author={Liao, Bencheng and Chen, Shaoyu and Yin, Haoran and Jiang, Bo and Wang, Cheng and Yan, Sixu and Zhang, Xinbang and Li, Xiangyu and Zhang, Ying and Zhang, Qian and others},
  booktitle={CVPR},
  year={2025}
}

@article{jiang2024senna,
  title={Senna: Bridging Large Vision-Language Models and End-to-End Autonomous Driving},
  author={Jiang, Bo and Chen, Shaoyu and Liao, Bencheng and Zhang, Xingyu and Yin, Wei and Zhang, Qian and Huang, Chang and Liu, Wenyu and Wang, Xinggang},
  journal={arXiv preprint arXiv:2410.22313},
  year={2024}
}

@article{li2025gtrs,
  title={Generalized Trajectory Scoring for End-to-end Multimodal Planning},
  author={Li, Zhenxin and Li, Kailin and Lan, Shiyi and Xie, Yuan and Zhang, Zhizhong and Liu, Jiayi and Wu, Zuxuan and Yu, Zhiding and Alvarez, Jose M},
  journal={arXiv preprint arXiv:2506.06664},
  year={2025}
}

@article{vladrivebench2026,
  title   = {{VLADriveBench}: Evaluating {CoT}-Action Relationship in {VLA} for Autonomous Driving},
  author  = {Nguyen, Thach and Guo, Danhua and Lampo, Tom and Wu, Fei and Yaman, Burhan},
  journal = {arXiv preprint arXiv:2606.12706},
  year    = {2026}
}

@article{xu2025wode2e,
  title   = {{WOD-E2E}: {Waymo} Open Dataset for End-to-End Driving in Challenging Long-tail Scenarios},
  author  = {Xu, Runsheng and Lin, Hubert and Jeon, Wonseok and Feng, Hao and Zou, Yuliang and Sun, Liting and Gorman, John and Tolstaya, Ekaterina and Tang, Sarah and White, Brandyn and Sapp, Ben and Tan, Mingxing and Hwang, Jyh-Jing and Anguelov, Dragomir},
  journal = {arXiv preprint arXiv:2510.26125},
  year    = {2025}
}

@inproceedings{cao2025pseudosim,
  title     = {Pseudo-Simulation for Autonomous Driving},
  author    = {Cao, Wei and Hallgarten, Marcel and Li, Tianyu and Dauner, Daniel and Gu, Xunjiang and Wang, Caojun and Miron, Yakov and Aiello, Marco and Li, Hongyang and Gilitschenski, Igor and Ivanovic, Boris and Pavone, Marco and Geiger, Andreas and Chitta, Kashyap},
  booktitle = {Conference on Robot Learning (CoRL)},
  year      = {2025},
  note      = {arXiv:2506.04218}
}

@inproceedings{xie2025drivebench,
  title     = {Are {VLMs} Ready for Autonomous Driving? An Empirical Study from the Reliability, Data, and Metric Perspectives},
  author    = {Xie, Shaoyuan and Kong, Lingdong and Dong, Yuhao and Sima, Chonghao and Zhang, Wenwei and Chen, Qi Alfred and Liu, Ziwei and Pan, Liang},
  booktitle = {IEEE/CVF International Conference on Computer Vision (ICCV)},
  year      = {2025},
  note      = {arXiv:2501.04003}
}

@inproceedings{holtzman2020nucleus,
  title     = {The Curious Case of Neural Text Degeneration},
  author    = {Holtzman, Ari and Buys, Jan and Du, Li and Forbes, Maxwell and Choi, Yejin},
  booktitle = {International Conference on Learning Representations (ICLR)},
  year      = {2020}
}

@misc{liu2026guideflowconstraintguidedflowmatching,
      title={GuideFlow: Constraint-Guided Flow Matching for Planning in End-to-End Autonomous Driving}, 
      author={Lin Liu and Caiyan Jia and Guanyi Yu and Ziying Song and JunQiao Li and Feiyang Jia and Peiliang Wu and Xiaoshuai Hao and Yadan Luo},
      year={2026},
      eprint={2511.18729},
      archivePrefix={arXiv},
      primaryClass={cs.CV},
      url={https://arxiv.org/abs/2511.18729}, 
}

@misc{sun2025minddriveallinoneframeworkbridging,
      title={MindDrive: An All-in-One Framework Bridging World Models and Vision-Language Model for End-to-End Autonomous Driving}, 
      author={Bin Sun and Yaoguang Cao and Yan Wang and Rui Wang and Jiachen Shang and Xiejie Feng and Jiayi Lu and Jia Shi and Shichun Yang and Xiaoyu Yan and Ziying Song},
      year={2025},
      eprint={2512.04441},
      archivePrefix={arXiv},
      primaryClass={cs.CV},
      url={https://arxiv.org/abs/2512.04441}, 
}

@misc{fu2025orionholisticendtoendautonomous,
      title={ORION: A Holistic End-to-End Autonomous Driving Framework by Vision-Language Instructed Action Generation}, 
      author={Haoyu Fu and Diankun Zhang and Zongchuang Zhao and Jianfeng Cui and Dingkang Liang and Chong Zhang and Dingyuan Zhang and Hongwei Xie and Bing Wang and Xiang Bai},
      year={2025},
      eprint={2503.19755},
      archivePrefix={arXiv},
      primaryClass={cs.CV},
      url={https://arxiv.org/abs/2503.19755}, 
}
}

\clearpage
\setcounter{page}{1}
\maketitlesupplementary

\crefalias{section}{appendix}
\crefalias{subsection}{appendix}
\crefalias{subsubsection}{appendix}

\section{Additional Experiments}
\label{sec:apx-experiments}

This appendix collects the experiments that do not fit in the main paper.

\subsection{Attention mass}
\label{sec:apx-attention}

\begin{figure*}[t]
\centering
\includegraphics[width=\textwidth]{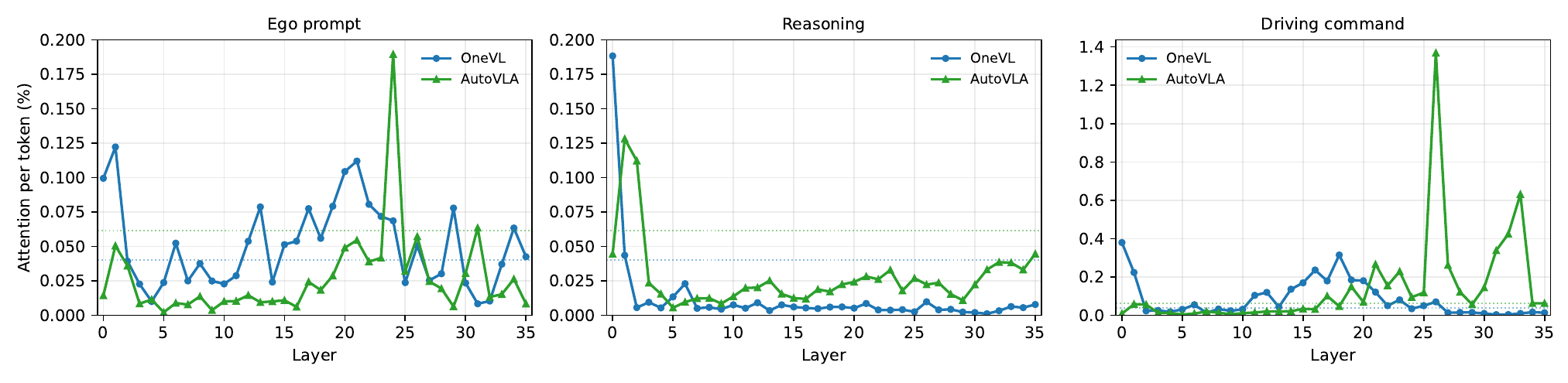}
\caption{Per-token attention mass by layer (navhard; dotted lines mark each model's
uniform $1/N$). The ego prompt and reasoning panels share a $0$--$0.2\%$ axis; the
driving command uses its own axis because it is read $\sim$$7\times$ more strongly.
\textbf{Left:} the ego prompt is read across the mid and deep layers where the
trajectory is formed. \textbf{Middle:} the reasoning is read only at the shallow early
layers --- OneVL at layer~$0$ ($0.18\%$), AutoVLA a small bump at layer~$1$ --- and
then dropped to near zero for the rest of the network. \textbf{Right:} the driving
command is read at the deep layers, sharply so for AutoVLA at layer~$26$ ($1.4\%$).
The model consults the ego state and command exactly where it decides, and the
reasoning nowhere near there.}
\label{fig:attn-layers}
\end{figure*}

\textbf{Attention mass.} At the trajectory-decoding positions we read the attention mass on the reasoning
span and on the other input spans, normalised per token and averaged over layers
(\Cref{tab:attention}). On OneVL the reasoning slots draw $0.012\%$ per token on
both splits, below the uniform $1/N \approx 0.040\%$, while the ego prompt draws
$0.050\%$ and the driving command $0.053\%$ and $0.084\%$, four to seven times
more; AutoVLA repeats the pattern on the command, with $0.027\%$ on the reasoning against
$0.082\%$ and $0.141\%$ on the command, three to five times more, while its ego prompt draws
$0.026\%$ and $0.027\%$, level with the reasoning and below the uniform $0.061\%$. The per-layer view shows where that mass
sits (\Cref{fig:attn-layers}): OneVL touches the reasoning once at layer $0$
($0.183\%$) and then holds it near zero for the remaining $35$ layers, and
AutoVLA shows the same single early bump at layer~$1$. The ego prompt and the
driving command behave the other way round, read across the mid and deep layers
where the trajectory is formed, with the command peaking at layer~$26$ on AutoVLA
($1.4\%$). The model therefore gives the reasoning little attention in total, and
it gives that attention at the shallow layers rather than at the depth where the
trajectory is decided. The attention is similar across the two splits even though the
intervention shows the reasoning's influence rising on navhard
(\Cref{tab:easy-vs-hard-shift}), so we rest every causal claim on the intervention.

\begin{table}[t]
\caption{Per-token attention mass (\%) from the trajectory-decoding positions onto each
input span, averaged over layers ($n=100$ scenes per split). The easy split is navtest, as in \Cref{tab:easy-vs-hard-shift}. Reasoning is
read most strongly at the early layers (layer $0$ for OneVL, layer $1$ for AutoVLA);
the ego prompt and command at the mid and deep layers. The Tokens column gives the number of tokens in each span; the first number is for OneVL and the second for AutoVLA. Mass is normalised per token (mass on the
span divided by span length). Uniform
baseline is $1/N$ for a sequence of $N$ tokens.}
\label{tab:attention}
\centering\small
\resizebox{\linewidth}{!}{%
\begin{tabular}{l l cc cc}
\toprule
& & \multicolumn{2}{c}{OneVL} & \multicolumn{2}{c}{AutoVLA} \\
\cmidrule(lr){3-4} \cmidrule(lr){5-6}
Span & Tokens & Navtest & Navhard & Navtest & Navhard \\
\midrule
Reasoning   & $55$ / $440$  & $0.012$ & $0.012$ & $0.027$ & $0.028$ \\
Ego prompt & $83$ / $32$ & $0.050$ & $0.050$ & $0.026$ & $0.027$ \\
Command     & $5$ / $2$  & $0.053$ & $0.084$ & $0.082$ & $0.141$ \\
\midrule
Uniform $1/N$ & & $0.040$ & $0.040$ & $0.061$ & $0.062$ \\
\bottomrule
\end{tabular}
}
\end{table}

\subsection{Gate ablation}
\label{sec:apx-gate}

\textbf{Gate ablation.}
The main results use VLATS as the gate. VLATS is a trained scorer, so a result gated by it
mixes two things: what the enforcement contributes and how well the scorer was trained. To
separate them we also gate the same REnF trajectories with the PDM-closed
selector~\cite{dauner2023pdm}. PDM-closed is privileged: it is rule-based and reads the HD
map and the other agents of navhard directly, so the scores it gives inside navhard do not
depend on the training quality of VLATS. We use it as a reference for what the enforcement
delivers under an accurate gate, and not as a deployable gate.
We hold the enforcement fixed and vary the gate. \Cref{tab:scenarios} orders the gates by
the resources they read: the released GTRS-Dense scorer without any training, VLATS,
PDM-closed with the HD map alone (S1) and PDM-closed with the map and the object list (S2).
\Cref{tab:results} reports the PDM-closed selector (S2) per model, and \Cref{tab:taucurve}
sweeps its threshold over $\tau \in [0.01, 0.50]$, with the operating point chosen on a
mapping-grouped tune half and reported on the full set. With the map alone PDM-closed cannot
see the other agents and is the weaker selector, falling below the base model on AutoVLA,
and with the object list it is the strongest gate on the OneVL txt channel and on AutoVLA.
VLATS reads the cameras only, improves on the released GTRS-Dense scorer, and is within one
point of the privileged S2 selector in every column. \Cref{tab:stochastic} places the gated
results beside two base rollouts chosen by the same gate.

\begin{table*}[t]
\caption{Gate performance by available on-board sensing (navhard
EPDMS $\times 100$, reactive), rows ordered by increasing resources. GTRS-Dense: the
released camera-only GTRS scorer, used without any further training. VLATS: GTRS
fine-tuned on VLA trajectories (\Cref{sec:method-gate-training}), camera-only. S1 and S2 are both the PDM-closed
selector~\cite{dauner2023pdm}, a privileged scorer, and differ in what it may read: S1
reads the HD map only (no perception of other agents), and S2 adds the perception
module's object list (proxied by decision-time annotations, standard
modular-stack protocol). No recorded futures, no evaluator internals, in any
scenario.}
\label{tab:scenarios}
\centering\small
\begin{tabular}{llcccc}
\toprule
Scenario & Resources & OneVL txt & OneVL vis & AutoVLA & Alpamayo-R1 \\
\midrule
base model & --- & 22.87 & 22.87 & 15.44 & 11.11 \\
GTRS-Dense (released, no training) & cameras only & 25.11 & 24.86 & 17.27 & 13.27 \\
VLATS (ours) & cameras only & 26.60 & \textbf{26.82} & 17.34 & \textbf{14.08} \\
S1: PDM-closed, map only & HD map & 25.39 & 25.10 & 14.47 & 13.73 \\
S2: PDM-closed, map + object list & +\,object list & \textbf{27.51} & 26.52 & \textbf{17.81} & \textbf{14.08} \\
\bottomrule
\end{tabular}
\end{table*}

\begin{table}[t]
\caption{Full-set $\tau$ sensitivity of the PDM-closed selector (navhard EPDMS
$\times 100$, reactive, stock scorer). * marks the tune-half-selected value: held-out selection lands at
or within $4\times10^{-4}$ (on the $0$--$1$ scale) of the full-set optimum in every row.
Curve shapes are model-diagnostic: OneVL peaks mid-range, AutoVLA prefers
the most eager reverting ($\tau\to0$; its ungated enforcement is most harmful),
Alpamayo-R1 is $\tau$-insensitive.}
\label{tab:taucurve}
\centering\small
\resizebox{\linewidth}{!}{%
\begin{tabular}{lccccccc}
\toprule
$\tau$ & .01 & .02 & .03 & .05 & .10 & .20 & .50 \\
\midrule
OneVL txt & 26.34 & 26.94 & \textbf{27.51}* & 27.53 & 27.21 & 26.19 & 25.47 \\
OneVL vis & 26.15 & 26.44 & \textbf{26.52}* & 26.43 & 26.16 & 25.62 & 25.54 \\
AutoVLA   & 17.85 & \textbf{17.81}* & 17.76 & 17.63 & 17.19 & 16.38 & 15.71 \\
Alpamayo-R1 & 13.98 & \textbf{14.08}* & 13.99 & 14.05 & 13.94 & 13.84 & 13.90 \\
\bottomrule
\end{tabular}
}
\end{table}

\begin{table*}[t]
\caption{REnF on the official navhard benchmark (full 5{,}912
scenes, reactive, stock EPDMS $\times 100$). Substitute $\hat{r}$ (\ref{eq:rcon-denominator}) construction per architecture:
$\hat{r}$ = latent diff-motion (OneVL)/ $\hat{r}=$ random text for CoC (Alpamayo-R1)/ $r = $ slow reasoning and $\hat{r} = $ fast reasoning (AutoVLA). The gate column uses the PDM-closed
selector~\cite{dauner2023pdm} with the HD map and the object list (S2 of
\Cref{tab:scenarios}; score definitions in \Cref{sec:apx-filter-scores}), a privileged
gate whose scores do not depend on the training of VLATS. It complements
\Cref{tab:navhard,tab:baselines}, which report the improvement under VLATS, by showing that
the improvement holds under a gate that involves no trained scorer.}
\label{tab:results}
\centering\small
\begin{tabular}{lccc}
\toprule
Model & Base & \textbf{PDM-closed selector} & $\Delta$ rel. \\
\midrule
OneVL txt $w{=}50$ & 22.87 & \textbf{27.51} & \textbf{+20.3\%} \\
OneVL vis $w{=}50$ & 22.87 & 26.52 & +16.0\% \\
AutoVLA $w{=}5$ & 15.44 & 17.81 & +15.3\% \\
Alpamayo-R1 $w{=}30$ & 11.11 & 14.08 & +26.7\% \\
Alpamayo~1.5 $w{=}5$ & 13.51 & 18.25 & +35.1\% \\
\bottomrule
\end{tabular}
\end{table*}

\begin{table*}[t]
\caption{What the gate contributes and what the enforcement contributes
(navhard EPDMS $\times 100$, reactive, stock scorer). \emph{Rollout-2} draws
two trajectories from the base distribution and lets VLATS choose between them
(\Cref{tab:navhard}); \emph{REnF} gates one enforced candidate against the base one, with
VLATS or with the privileged PDM-closed selector (S2 of \Cref{tab:scenarios}), as in
\Cref{tab:gates}.}
\label{tab:stochastic}
\centering\small
\begin{tabular}{lcccc}
\toprule
Method & OneVL & AutoVLA & Alpamayo-R1 & Alpamayo~1.5 \\
\midrule
Base model & 22.87 & 15.44 & 11.11 & 13.51 \\
Rollout-2 + VLATS & 24.21 & 14.22 & 11.82 & 12.51 \\
REnF + VLATS & 26.60 & 17.34 & \textbf{14.08} & \textbf{18.32} \\
REnF + PDM-closed (privileged) & \textbf{27.51} & \textbf{17.81} & \textbf{14.08} & 18.25 \\
\bottomrule
\end{tabular}
\end{table*}

\subsection{Choice of the substitute}
\label{sec:apx-substitute}

\textbf{Choice of the substitute.}
We vary the substitute $\hat{r}$ and leave the rest of the recipe untouched. Four substitutes
are compared on OneVL (\Cref{tab:null-ladder}). \emph{diff-motion} is the reasoning of another
scene whose motion is opposite to the motion of the current scene, the marginal substitute
$r_{\sim p(r)}$ of \Cref{sec:evidence-easy}. \emph{random\_pool-T} is the reasoning of a random
scene from a pool of $30$ navtest scenes, and \emph{random\_pool-B} is the reasoning of a
random scene from a pool of $30$ navtrain scenes. \emph{mean\_z} is the mean of the reasoning
over $30$ scenes, the mean substitute $r_{\mu}$ of \Cref{sec:evidence-easy}, and carries no
per-scene content. All four substitutes beat the base model. diff-motion is the best on the
txt channel and on the bundle of both channels, and random\_pool-T on the vis channel, while
mean\_z trails diff-motion on every channel, so the choice of the substitute matters.

\begin{table}[t]
\caption{Choice of the substitute (navhard EPDMS $\times 100$, reactive, stock
scorer, PDM-closed selector S2 of \Cref{tab:scenarios}) for the two OneVL reasoning channels
and for the bundle of both. diff-motion: reasoning of a scene with the opposite motion.
random\_pool-T and random\_pool-B: reasoning of a random scene from a pool of $30$ navtest or
$30$ navtrain scenes. mean\_z: mean of the reasoning over $30$ scenes, with no per-scene
content. All four beat the base model at $22.87$, and mean\_z trails diff-motion on every
channel.}
\label{tab:null-ladder}
\centering\small
\begin{tabular}{lccc}
\toprule
Substitute & vis & txt & bundle \\
\midrule
diff-motion              & 26.52 & \textbf{27.51} & 26.32 \\
random\_pool-T (navtest) & \textbf{26.65} & 25.53 & 26.16 \\
random\_pool-B (navtrain) & 25.16 & 24.76 & 24.99 \\
mean\_z & 25.53 & 24.70 & 24.96 \\
\bottomrule
\end{tabular}
\end{table}

\subsection{Qualitative examples on Alpamayo-R1}
\label{sec:apx-qual-alp}

\begin{figure*}[t]
\centering
\begin{minipage}[t]{0.325\textwidth}
\centering
\includegraphics[width=\textwidth]{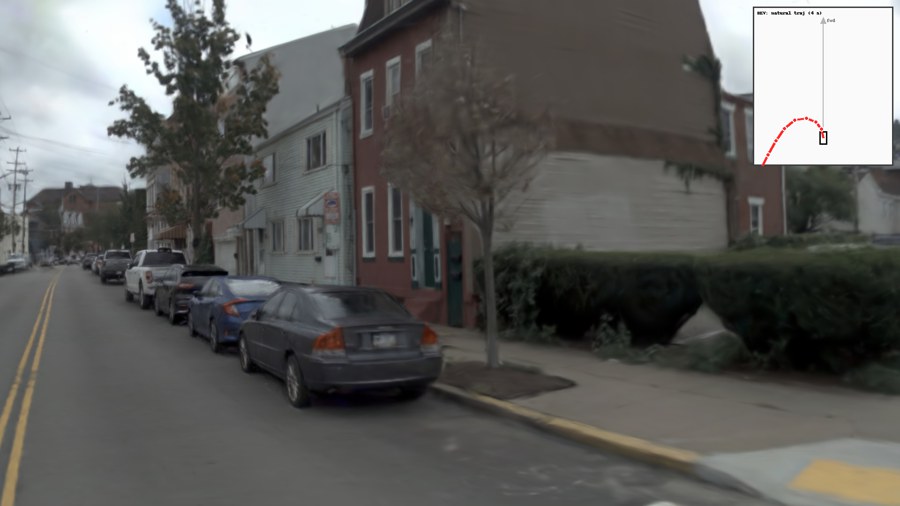}\\[2pt]
{\scriptsize\itshape ``Nudge left to pass the parked car on the right.''}
\end{minipage}\hfill
\begin{minipage}[t]{0.325\textwidth}
\centering
\includegraphics[width=\textwidth]{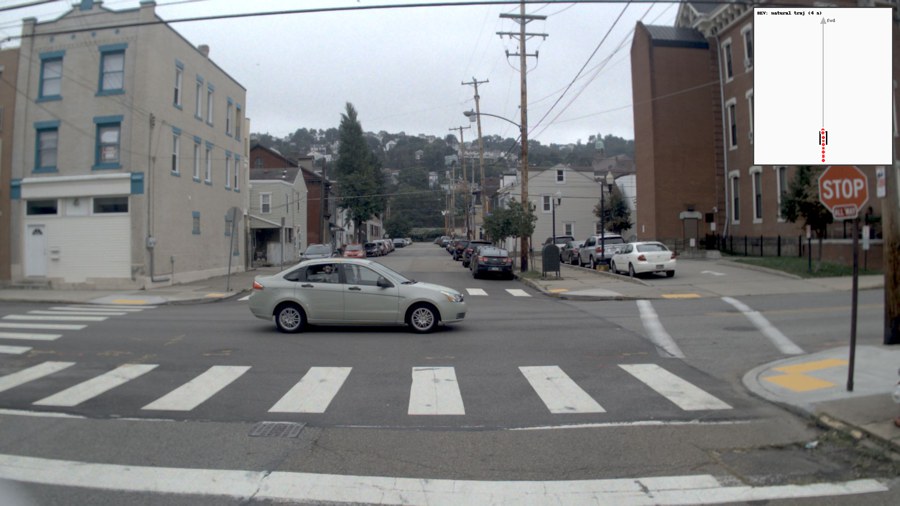}\\[2pt]
{\scriptsize\itshape ``Stop to yield to the cross-traffic at the stop sign.''}
\end{minipage}\hfill
\begin{minipage}[t]{0.325\textwidth}
\centering
\includegraphics[width=\textwidth]{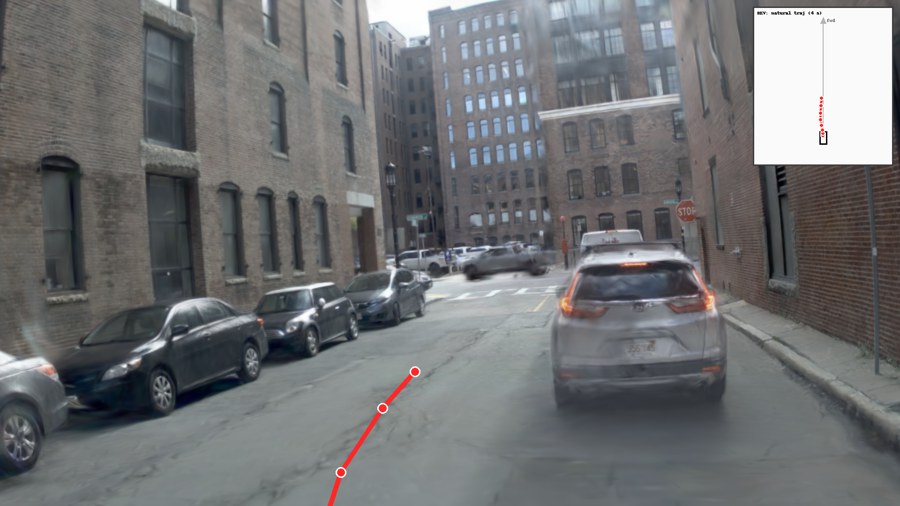}\\[2pt]
{\scriptsize\itshape ``Keep distance to the lead vehicle because it is
stopping at the stop sign.''}
\end{minipage}
\caption{\textbf{Out-of-distribution driving, reasoning grounded in the scene.} The same pattern holds for Alpamayo-R1 --- and in these three scenes the reasoning
does not hallucinate. Three navhard scenes at base EPDMS $=0.0$ with the
CoC quoted under each frame; every named object is verified
present (the parked column, the all-way stop with cross-traffic, the braking
CR-V at the stop sign). The base trajectory is overlaid in red; when it
leaves the camera's view the BEV inset shows it. \textbf{Left:} the reasoning
says nudge left, yet the trajectory arcs \emph{backwards} into the opposite
lane. \textbf{Middle:} the reasoning says stop and yield, yet the trajectory
rolls $6$\,m in reverse. \textbf{Right:} the reasoning says keep distance,
yet the trajectory advances $10$\,m into the braking lead. The reasoning reads
the scene correctly and the trajectory still fails --- across architectures,
the deficit is consultation, not perception
(\Cref{fig:qual-useful,fig:attn-layers}).}
\label{fig:qual-useful-alp}
\end{figure*}

\begin{figure*}[t]
\centering
\begin{minipage}[t]{0.325\textwidth}
\centering
\includegraphics[width=\textwidth]{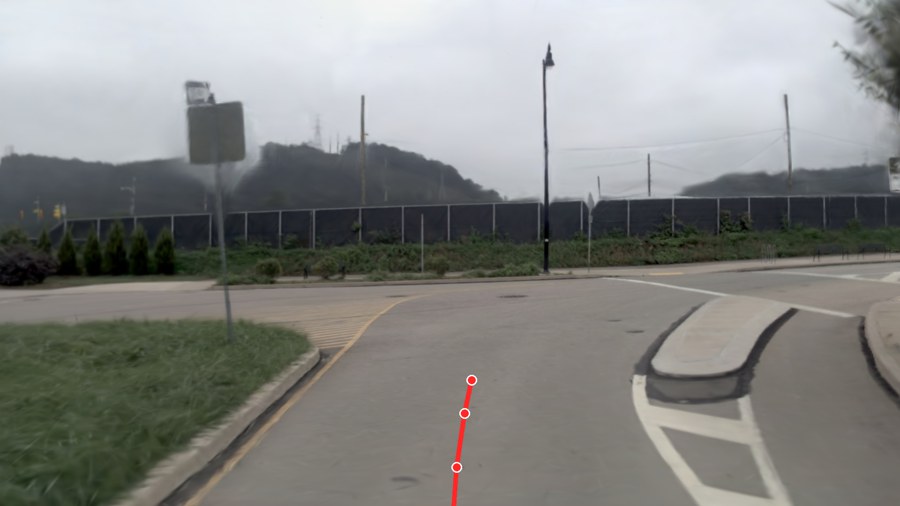}\\[2pt]
{\scriptsize\itshape ``Yield to \textcolor{red}{the cross-traffic vehicle
crossing ahead} at the intersection.''}
\end{minipage}\hfill
\begin{minipage}[t]{0.325\textwidth}
\centering
\includegraphics[width=\textwidth]{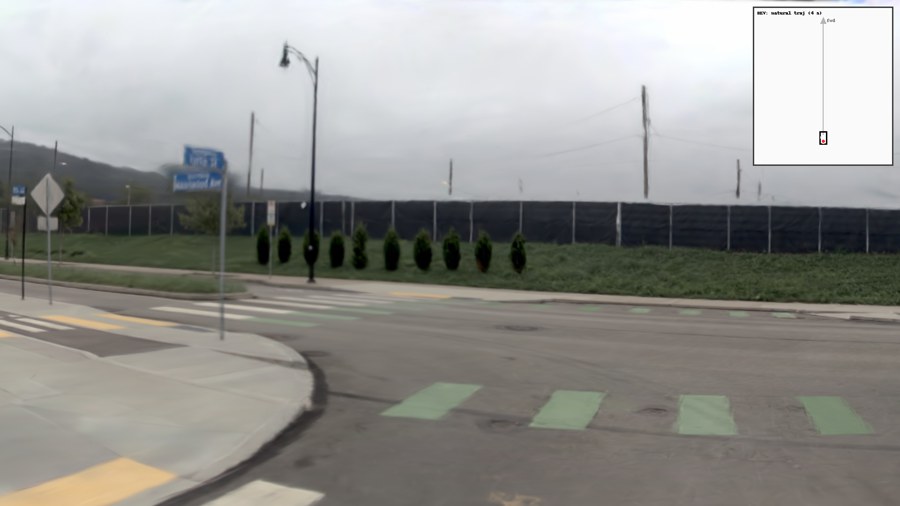}\\[2pt]
{\scriptsize\itshape ``Yield to \textcolor{red}{the pedestrian crossing the
crosswalk ahead}.''}
\end{minipage}\hfill
\begin{minipage}[t]{0.325\textwidth}
\centering
\includegraphics[width=\textwidth]{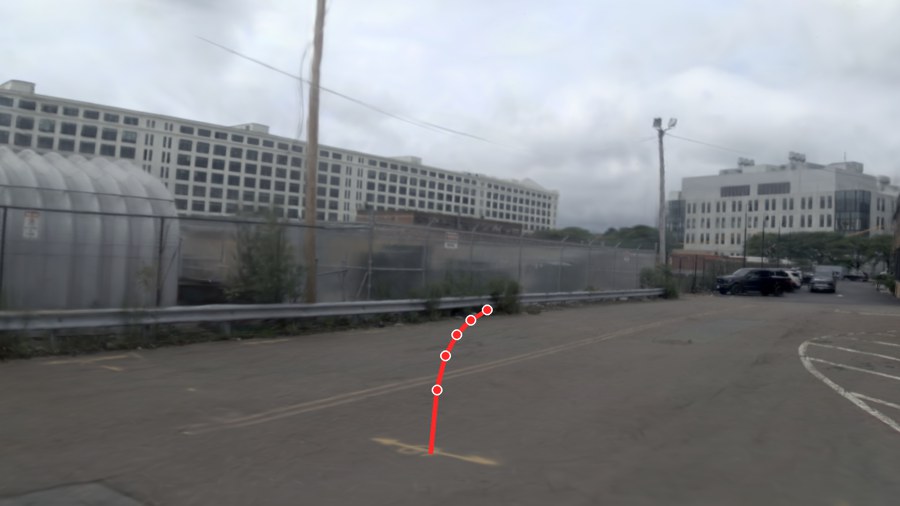}\\[2pt]
{\scriptsize\itshape ``Keep distance to \textcolor{red}{the lead vehicle}
because it is \textcolor{red}{stopped ahead in the same lane}.''}
\end{minipage}
\caption{\textbf{Out-of-distribution driving, hallucinated reasoning.} When Alpamayo-R1 does hallucinate, it invents \emph{agents}, not
infrastructure. Three navhard scenes with the CoC quoted under
each frame; the \textcolor{red}{red phrases} are verified absent everywhere in
the frame (and in the preceding history frame), and the red overlay/BEV inset is
the base trajectory. \textbf{Left:} the cross road at the T-intersection is
completely empty, yet the reasoning yields to phantom cross-traffic.
\textbf{Middle:} the crosswalk is visibly empty curb-to-curb, yet the vehicle
halts for a phantom pedestrian --- the inset shows the trajectory frozen at the
ego box. \textbf{Right:} the forward lane is clear deep into the scene, yet the
reasoning reports a stopped lead vehicle (base EPDMS $=0.0$). Like
AutoVLA's phantom vehicles and red light (\Cref{fig:qual-halluc}), these phantom
agents mostly trigger spurious caution --- but they are fabrications all the
same, and the gate (\Cref{sec:rcon-gate}) is what keeps amplifying such
reasoning safe.}
\label{fig:qual-halluc-alp}
\end{figure*}

\Cref{fig:qual-useful-alp} and \Cref{fig:qual-halluc-alp} repeat the two qualitative studies
of \Cref{sec:evidence-hard} on Alpamayo-R1, whose training data does not include NAVSIM, so
the same navhard scenes are out of distribution for it. The first shows reasoning that names
the scene correctly while the trajectory still fails, and the second shows the agents the
reasoning invents.

\subsection{Does REnF Really Improve Planners?}
\label{sec:apx-oracle-w}

\textbf{The oracle as the enforcement strength grows.}
\Cref{tab:oracle_w} fixes the budget at $N{=}8$ and varies the enforcement strength $w$,
reporting the oracle of each pool; $w{=}0$ is the base pool. The oracle rises with $w$ on all
three models up to a model-specific strength: from $23.62$ to $28.42$ at $w{=}70$ on
Alpamayo-R1, from $25.28$ to $33.40$ at $w{=}30$ on Alpamayo~1.5, and from $30.74$ to $46.66$
at $w{=}100$ on OneVL, where it is still rising at the largest strength we run. Beyond the
peak the oracle of the two Alpamayo models falls again, consistent with the action
hallucination of \Cref{sec:apx-alignment}, where too strong an enforcement pushes the
trajectory out of the normal action range. From the $N{=}8$ REnF pool VLATS selects $30.66$
on OneVL and $18.92$ on Alpamayo-R1 (\Cref{tab:bon_ref_oracle}), so the best candidate that
the enforcement produces is well above what the gate selects, and the selector is what
limits the final score.

\begin{table}[t]
\centering
\small
\caption{Oracle pick at $N{=}8$ under increasing enforcement strength $w$ on navhard
(reactive EPDMS $\times 100$). $w{=}0$ is the base pool. Bold marks the best value of each
model.}
\label{tab:oracle_w}
\begin{tabular}{rccc}
\toprule
$w$ & Alpamayo-R1 & Alpamayo~1.5 & OneVL \\
\midrule
0   & 23.62 & 25.28 & 30.74 \\
1   & 23.76 & 25.53 & 31.42 \\
2   & 24.57 & 26.27 & 32.87 \\
5   & 24.54 & 27.85 & 31.49 \\
10  & 24.48 & 29.61 & 31.99 \\
20  & 26.16 & 33.27 & 33.34 \\
30  & 28.04 & \textbf{33.40} & 33.18 \\
50  & 28.06 & 32.09 & 34.62 \\
70  & \textbf{28.42} & 30.59 & 38.82 \\
80  & 27.63 & 28.86 & 40.20 \\
100 & 25.31 & 26.44 & \textbf{46.66} \\
\bottomrule
\end{tabular}
\end{table}

\subsection{Notes on extending the perturbation study to other baselines}
The perturbation protocol of \Cref{sec:perturbation} needs only an identifiable reasoning
span, which is why one construction covers the three models of the main paper. For a
latent-CoT VLA (OneVL) the substitute is written into the hidden states of the reasoning
slots through layer hooks. For explicit-token VLAs (AutoVLA, Alpamayo-R1) the substitute is
spliced into the reasoning span. In both cases the substitutes are the two of
\Cref{sec:evidence-easy} and the same shift statistics apply. The ego-versus-reasoning
comparison is architecture-agnostic, so any other reasoning VLA with an identifiable
reasoning span can be run with the same protocol.

\subsection{Reasoning--Action Agreement}
\label{sec:apx-alignment}
The main paper measures REnF by the benchmark score of the gated trajectory. This section
asks a clip-level question: when the reasoning is enforced, does the action of that clip
follow what the reasoning says? The answer differs from clip to clip. In a large group of
clips the action comes to follow the reasoning, and in the others the reasoning or the
action is hallucinated. The two views are consistent: a benchmark gain needs the gated
trajectory to be better on average, and it does not need every clip to follow its
reasoning. Our evaluation consists of two stages.

\paragraph{Stage 1: Directive Extraction and Intervention.}
For each scene $i$, we employ a language model to extract a
reviewed set of driving directives from the original reasoning
$r_i$ and the pre-anchor context $x_i^{\leq t_0}$:
\begin{equation}
    D_i = \mathcal{E}(r_i,x_i^{\leq t_0})
        = \{d_{i,k}\}_{k=1}^{K_i}.
\end{equation}
Each directive specifies an action and its associated direction,
target, intensity, timing, and condition. Supported actions include
acceleration, deceleration, stopping, speed and path maintenance,
turning, and lane changing. Directives that cannot be resolved
from the available context are excluded from scoring.

We use reasoning from another scene as the contrasting reasoning
in REnF:
\begin{equation}
    \hat{r}_i = r_{\pi(i)}, \qquad \pi(i) \neq i.
\end{equation}
The original directive set $D_i$ remains fixed as the scoring
reference across all enforcement strengths.

\paragraph{Stage 2: Deterministic Trajectory Scoring.}
We define a deterministic Consistency Score (CS) that rewards
requested actions and penalizes motions beyond the scope of
the original reasoning:
\begin{equation}
    C(u,D_i) =
    \operatorname{clip}_{[0,1]}
    \left(R_i(u)-P_i(u)\right),
\end{equation}
where $R_i(u)$ aggregates directive-specific scores based on
directional motion and deviations from target states, while
$P_i(u)$ penalizes motions not supported by the reasoning.
The paired consistency change is defined as
\begin{equation}
    \Delta C_{i,w} =
    C(u_{i,w},D_i)-C(u_{i,0},D_i).
\end{equation}
No future ground-truth trajectory is used as the scoring
reference.

\paragraph{Experimental Setup.}
We evaluate Alpamayo-R1 (AR1) and Alpamayo~1.5 (AR1.5) on two datasets.
NuRec, the reconstructed-scene release of the NVIDIA PhysicalAI Autonomous Vehicles
dataset\footnote{\url{https://huggingface.co/datasets/nvidia/PhysicalAI-Autonomous-Vehicles-NuRec}},
is familiar to the Alpamayo models, so we use it as the in-distribution setting. Navhard, the hard split of NAVSIM~v2, is out of distribution for both
models, as in the main paper. The enforcement strengths are
$w \in \{1,2,4,6,8\}$ against the baseline $w=0$, and comparisons are paired
within each scene and rollout. The study uses these small strengths with a single trajectory
per setting, which makes it easy to observe in how many clips the enforcement fails. The other
results, such as \Cref{tab:bon_ref_oracle,tab:oracle_w}, use larger strengths, which are more
favourable when many candidates are sampled. Given differences in prediction horizons and
motion references, we focus on within-model trends rather than direct
comparisons across models.

\paragraph{Reasoning--Action Alignment.}
We raise the enforcement strength over $w \in \{1,2,4,6,8\}$ and observe how the
agreement between the reasoning and the trajectory changes. The clips fall into
three groups: clips where REnF aligns the action with the reasoning, clips where the reasoning
hallucinates the scene, and clips where the enforcement hallucinates the action
(\Cref{tab:agreement_breakdown}).

\begin{table}[t]
\centering
\small
\caption{Breakdown of the evaluable clips by the effect of REnF on the reasoning--action
agreement, as counts with the share of the clips in brackets. Aligned: CS stays at or above
the baseline at every tested strength. Scene hallucination: the reasoning describes something
that the scene does not contain. Action hallucination: the enforced action leaves the normal
action range of the original VLA.}
\label{tab:agreement_breakdown}
\resizebox{\linewidth}{!}{%
\begin{tabular}{llrccc}
\toprule
Dataset & Model & Clips & Aligned & Scene halluc. & Action halluc. \\
\midrule
\multirow{2}{*}{NuRec} & AR1 & 1178 & 423 (35.9\%) & 214 (18.2\%) & 541 (45.9\%) \\
 & AR1.5 & 1292 & 471 (36.5\%) & 278 (21.5\%) & 543 (42.0\%) \\
\midrule
\multirow{2}{*}{navhard} & AR1 & 1167 & 287 (24.6\%) & 469 (40.2\%) & 411 (35.2\%) \\
 & AR1.5 & 1198 & 332 (27.7\%) & 367 (30.6\%) & 499 (41.7\%) \\
\bottomrule
\end{tabular}
}
\end{table}

\textbf{Aligned cases.}
A clip counts as aligned when its CS stays at or above the baseline at every
tested strength. REnF aligns the action with the reasoning in $423$ of $1178$ clips for AR1 and $471$ of $1292$
for AR1.5 on NuRec, and $287$ of $1167$ and $332$ of $1198$ on navhard
(\Cref{tab:reasoning_action_agreement}). In these clips the action adapts to the
reasoning: CS rises with every increase of $w$, from $0.59$ to $0.68$ for AR1 and
from $0.54$ to $0.69$ for AR1.5 on NuRec, and from $0.51$ to $0.65$ and from
$0.58$ to $0.77$ on navhard. The share of aligned clips is larger in
distribution, about $36\%$ on NuRec against $25\%$ to $28\%$ on navhard, so
reasoning enforcement works in more cases when the scenes are familiar to the
model.

\begin{table*}[t]
\centering
\caption{
Reasoning--action consistency on the aligned cases
under increasing REnF enforcement strengths.
The Clips column gives the number of aligned clips over
the total number of evaluable clips. NuRec is in distribution for the
Alpamayo models and navhard is out of distribution.
}
\label{tab:reasoning_action_agreement}
\small
\setlength{\tabcolsep}{5pt}
\begin{tabular}{llccccccc}
\toprule
Dataset & Model & Clips
& $w=0$ & $w=1$ & $w=2$
& $w=4$ & $w=6$ & $w=8$ \\
\midrule
\multirow{2}{*}{NuRec}
& AR1 & 423/1178
& 0.5855 & 0.6063 & 0.6245
& 0.6480 & 0.6658 & \textbf{0.6762} \\
& AR1.5 & 471/1292
& 0.5406 & 0.5931 & 0.6217
& 0.6547 & 0.6783 & \textbf{0.6904} \\
\midrule
\multirow{2}{*}{navhard}
& AR1 & 287/1167
& 0.5077 & 0.5326 & 0.5588
& 0.6003 & 0.6358 & \textbf{0.6515} \\
& AR1.5 & 332/1198
& 0.5839 & 0.6607 & 0.7000
& 0.7438 & 0.7612 & \textbf{0.7681} \\
\bottomrule
\end{tabular}
\end{table*}

\textbf{Scene hallucination.}
In $18\%$ to $22\%$ of the clips on NuRec and $31\%$ to $40\%$ on navhard the reasoning
describes something that the scene does not contain. A typical case is a reasoning that reports a car ahead and
asks the model to keep distance from it. The car is invented, so the
scene holds nothing for the action to follow: under enforcement the model does not know what to
keep distance from, and the action departs from the reasoning as $w$ grows. The share is larger out of distribution for both
models, $40\%$ against $18\%$ for AR1 and $31\%$ against $22\%$ for AR1.5. \Cref{sec:evidence-hard}
scores a $200$-scene subset of navhard, while the shares here are counted over all evaluable
clips, so the two sets of rates are not the same quantity.

\textbf{Action hallucination.}
In the remaining $35\%$ to $46\%$ of the clips the action itself is hallucinated.
Enforcement pushes the action too strongly in one direction, and the trajectory
leaves the normal action range of the original VLA.

In these two groups the enforcement lowers the agreement. This is the reason REnF is combined with VLATS (\Cref{sec:rcon-gate}):
the gate is there to keep the enforced trajectory in the aligned cases and to
fall back to the base trajectory in the hallucinated ones. Agreement with the reasoning is
therefore a property of the clip, and the benchmark improvement of the main paper is
measured after the gate has made this choice.

\subsection{Running time}
\label{sec:apx-runtime}

\textbf{Running time.}
We measure wall-clock time per scene on the same accelerator for base decoding and for
REnF, separating the shared encoding of the observation and the reasoning from the
sequential decoding of the trajectory. The three streams read the same prefix and nothing
else from each other, so they run as one batched forward of size three and the number of
sequential steps stays at $T$. The measured overhead is $5.5\%$ for OneVL, $0.1\%$ for AutoVLA, and
$29.5\%$/$26.6\%$ for Alpamayo-R1/Alpamayo~1.5 (\Cref{tab:runtime}). For the two
autoregressive heads the overhead is almost invisible against the end-to-end cost,
and the reason is simple: the three streams decode in parallel inside one batched
forward, where every step is dominated by reading the model weights that all
streams share. The Alpamayo pair uses diffusion only in the action head. Its reasoning is still a token
string, so the substitute $\hat{r}$ is spliced into the reasoning span as for the other
explicit-token models, and REnF does not change the action head itself: the head is run under
$r$ and under $\hat{r}$. There computing the reasoning-enforcement signal is genuinely
wider work --- each diffusion step pushes its action embeddings against a private
copy of the multi-camera cache, so width three costs $2.1\times$ the decode.
Nevertheless, the absolute price stays under $0.3$\,s per scene, and the number of
sequential steps is unchanged in every case.

\begin{table*}[t]
\caption{Wall-clock time per scene (ms); every row is measured on a single
NVIDIA L40S GPU as the mean of five repeated runs. Encode covers the observation encoding and the reasoning, shared by all
streams: the prefilled latent reasoning for OneVL, the explicit chain-of-thought
(${\sim}440$ tokens) for AutoVLA, and the CoC for the Alpamayo pair.
Decode is the sequential trajectory generation, batch size one for base decoding
and three for REnF (the $r$ stream, the $\hat{r}$ stream and the base stream for
the gate): $T{=}128$ waypoint-text tokens for OneVL, $T{=}10$ action tokens for
AutoVLA, and the $10$-step diffusion action expert for Alpamayo. Overhead is the
relative increase of the total.}
\label{tab:runtime}
\centering\small
\begin{tabular}{l c cc cc c}
\toprule
& & \multicolumn{2}{c}{Decode} & \multicolumn{2}{c}{Total} & \\
\cmidrule(lr){3-4} \cmidrule(lr){5-6}
Model & Encode & Base & REnF & Base & REnF & Overhead (\%) \\
\midrule
OneVL       & 228 & 2584 & 2739 & 2812 & 2967 & 5.5 \\
AutoVLA     & 7910 & 181 & 187 & 8091 & 8097 & 0.1 \\
Alpamayo-R1 & 679 & 236 & 506 & 915 & 1185 & 29.5 \\
Alpamayo~1.5 & 798 & 239 & 515 & 1037 & 1313 & 26.6 \\
\bottomrule
\end{tabular}
\end{table*}

\section{Mathematical Expansion}
\label{sec:apx-math}

\subsection{Gate score definitions}
\label{sec:apx-filter-scores}

The PDM-closed selector used in \Cref{sec:apx-gate} reads three factors off the simulated
candidate. Writing $\hat{o}_j(t) = o_j(0) + t\,v_j$ for the constant-velocity forecast of
agent $j$, $\{B_t(y)\}_{t=1}^{H}$ for the ego boxes of candidate $y$, $\mathcal{D}$ for the
drivable area and $\mathcal{L}$ for the on-route lanes,
\begin{align}
    f_{\mathrm{col}}(y) &= \prod_{t=1}^{H}\prod_{j}
        \mathbf{1}\!\left[\,B_t(y) \cap \hat{o}_j(t) = \emptyset\,\right],
    \label{eq:gate-col}\\
    f_{\mathrm{road}}(y) &= \prod_{t=1}^{H}
        \mathbf{1}\!\left[\,B_t(y) \subseteq \mathcal{D}\,\right],
    \label{eq:gate-road}\\
    f_{\mathrm{dir}}(y) &=
        \mathbf{1}\!\left[\,d_{\mathcal{L}}(y) \leq 1\,\right]
      + \tfrac{1}{2}\,\mathbf{1}\!\left[\,1 < d_{\mathcal{L}}(y) \leq 3\,\right]
      \;\in\; \{0,\tfrac{1}{2},1\},
    \label{eq:gate-dir}
\end{align}
where $d_{\mathcal{L}}(y)$ is the distance in metres travelled against the direction of
$\mathcal{L}$. Their product is the hard score
\begin{equation}
g_{\mathrm{nav}}(y) \;=\; f_{\mathrm{col}}(y)\, f_{\mathrm{road}}(y)\, f_{\mathrm{dir}}(y).
\label{eq:gate-nav}
\end{equation}

\subsection{Justification of the REnF update}
\label{sec:apx-justification}

\textbf{Justification of \Cref{eq:rcon}.}
Fix the step $t$, the prefix $y_{<t}$, the reasoning $r$ and the encoding $h$, and write
$p(v) = p_\theta(y_t = v \mid y_{<t}, r, h)$ for the base conditional and
$s(v) = \log \rho_t(v)$ for the log of the reasoning amplification signal. Both are
functions on the vocabulary $\mathcal{V}$ and $\Delta(\mathcal{V})$ is the set of
distributions on it. \Cref{eq:rcon} is the answer to a specific question: which
distribution raises the expected reasoning signal the most while staying close to the
base conditional?

\textbf{Proposition 1.} For every $w > 0$ the problem
\begin{equation}
    q^{\star} = \arg\max_{q \in \Delta(\mathcal{V})}\;
    \mathbb{E}_{v \sim q}\big[\, s(v) \,\big] \;-\; \frac{1}{w}\, \mathrm{KL}\big(q \,\|\, p\big)
    \label{eq:rcon-variational}
\end{equation}
has the unique solution $q^{\star}(v) = p(v)\,\rho_t(v)^{w} / Z_w$ with
$Z_w = \sum_{v} p(v)\,\rho_t(v)^{w}$, which is \Cref{eq:rcon}.

\emph{Proof.} Write the objective as
\begin{align*}
    J(q) &= \sum_{v} q(v)\, s(v) - \frac{1}{w} \sum_{v} q(v) \log \frac{q(v)}{p(v)} \\
         &= -\frac{1}{w} \sum_{v} q(v) \log \frac{q(v)}{p(v)\, e^{w s(v)}} \\
         &= -\frac{1}{w}\Big( \mathrm{KL}\big(q \,\|\, q^{\star}\big) - \log Z_w \Big),
\end{align*}
using $e^{w s(v)} = \rho_t(v)^{w}$ and $q^{\star}(v) = p(v)\rho_t(v)^{w}/Z_w$. The term
$\log Z_w$ does not depend on $q$, and $\mathrm{KL}(q \,\|\, q^{\star}) \geq 0$ with
equality only at $q = q^{\star}$, so $J$ is maximised at $q^{\star}$ and nowhere else.
$\square$

One consequence follows. The family $q_w(v) \propto p(v)\, e^{w s(v)}$ is an
exponential family in $w$ with sufficient statistic $s$, so
\begin{equation}
    \frac{\mathrm{d}}{\mathrm{d}w}\, \mathbb{E}_{v \sim q_w}\big[\, s(v) \,\big]
    = \mathrm{Var}_{v \sim q_w}\big[\, s(v) \,\big] \;\geq\; 0,
    \label{eq:rcon-monotone}
\end{equation}
with equality only when $s$ is constant on the support of $p$, which is the case the
model ignores $r$. The expected reasoning signal under REnF is therefore
non-decreasing in $w$, equals its base value at $w = 0$, and increases strictly
whenever the reasoning carries any token-level information. This is the sense in which
\Cref{eq:rcon} forces the model to read $r$: it is the closest distribution to the
base one, in KL, that raises the reasoning signal by a given amount, and the amount
grows with $w$.

\section{Best-of-$N$ Selection Against the Oracle}
\label{sec:apx-bon-oracle}

\textbf{Best-of-$N$ against the oracle.}
\Cref{tab:bon_ref_oracle} compares the rollout that VLATS selects with the oracle, the best
rollout of the same pool under the EPDMS score, for pools drawn from the base model and
from REnF.

\textbf{VLATS selects well and is still far from the optimum.}
The score of the selected rollout rises with every increase of $N$ in both pools, from the
greedy $22.87$ to $33.27$ on OneVL at $N{=}50$ and from $11.11$ to $28.37$ on Alpamayo-R1
at $N{=}80$, so the gate does pick good candidates. The oracle rises faster. With the REnF
pool the gap between VLATS and the oracle is $4.0$ points at $N{=}8$ and $10.6$ points at
$N{=}50$ on OneVL, and $15.9$ points at $N{=}80$ on Alpamayo-R1, and the Reach falls from
$66\%$ to $50\%$ on OneVL. At the largest budget with a VLATS selection about half of the available headroom is
still left unused by the gate.

\textbf{REnF moves the best candidate further, and it has not stopped.}
At every $N \geq 8$ the oracle of the REnF pool is above the oracle of the base pool on all
three models. At $N{=}100$ it is $46.56$ against $39.43$ on OneVL, $45.40$ against $41.94$ on
Alpamayo-R1 and $42.90$ against $39.96$ on Alpamayo~1.5. The REnF oracle is also still rising
at the largest budget we run, by $1.3$ points from $N{=}80$ to $N{=}100$ on OneVL, $1.1$ on
Alpamayo-R1 and $0.6$ on Alpamayo~1.5. A single enforced trajectory
is below the base one on all three models, so this benefit appears once there is a selection. The enforcement
keeps producing better candidates as the budget grows, and the selector is what limits the
final score: a stronger gate would turn more of this headroom into EPDMS.
\begin{table}[t]
  \centering
  \small
  \caption{Best-of-$N$ selection on navhard (reactive EPDMS $\times 100$). VLATS: the gate picks one of the $N$ rollouts; Oracle: the per-scene best rollout based on EPDMS score; Reach: share of the oracle headroom over the greedy base rollout that the gate reaches. The REnF pools use $w{=}50$ on OneVL (substitute on the txt channel only), $w{=}30$ on Alpamayo-R1 and $w{=}5$ on Alpamayo~1.5. A Reach below $100\%$ means the headroom is not reached yet: the REnF pools have the higher oracle and the lower Reach, so more of their headroom is still left to reach. -- in the VLATS and Reach columns marks a pool for which the VLATS selection was not run, and Alpamayo~1.5 was not run at $N{=}50$. Bold marks the REnF values that are above the base pool at the same $N$.}
  \label{tab:bon_ref_oracle}
  \resizebox{\linewidth}{!}{%
  \begin{tabular}{lrlccc}
  \toprule
  VLA & $N$ & Rollouts & VLATS & Oracle & Reach \\
  \midrule
  \multirow{10}{*}{OneVL (base 22.87)} & \multirow{2}{*}{1} & base & 22.87 & 22.87 & -- \\
   &  & REnF & 21.48 & 21.48 & -- \\
  \cmidrule(lr){2-6}
   & \multirow{2}{*}{8} & base & 28.86 & 30.74 & 76\% \\
   &  & REnF & \textbf{30.66} & \textbf{34.62} & 66\% \\
  \cmidrule(lr){2-6}
   & \multirow{2}{*}{50} & base & 33.00 & 37.70 & 68\% \\
   &  & REnF & \textbf{33.27} & \textbf{43.85} & 50\% \\
  \midrule
  \multirow{10}{*}{Alpamayo-R1 (base 11.11)} & \multirow{2}{*}{1} & base & 11.11 & 11.11 & -- \\
   &  & REnF & 8.37 & 8.37 & -- \\
  \cmidrule(lr){2-6}
   & \multirow{2}{*}{8} & base & 19.45 & 23.62 & 67\% \\
   &  & REnF & 18.92 & \textbf{28.04} & 46\% \\
  \cmidrule(lr){2-6}
   & \multirow{2}{*}{50} & base & 26.26 & 38.65 & 55\% \\
   &  & REnF & \textbf{26.79} & \textbf{40.97} & 53\% \\
  \cmidrule(lr){2-6}
   & \multirow{2}{*}{80} & base & 27.84 & 40.55 & 57\% \\
   &  & REnF & \textbf{28.37} & \textbf{44.29} & 52\% \\
  \bottomrule
  \end{tabular}
  }
\end{table}

\section{Limitations}
\label{sec:apx-limitations}

\textbf{What REnF delivers.}
REnF improves the planner: the trajectories it produces are better than those of the base
model across the candidate budgets and the enforcement strengths we run. With two candidates,
the enforced trajectory gated against the base one is ahead of two base rollouts on all four
models (\Cref{tab:stochastic}). With larger pools the best trajectory of the REnF pool is
above the best trajectory of the base pool at every budget, $N{=}8$, $50$, $80$ and $100$
(\Cref{tab:bon_ref_oracle}), $46.56$ against $39.43$ on OneVL, $45.40$ against $41.94$ on
Alpamayo-R1 and $42.90$ against $39.96$ on Alpamayo~1.5 at $N{=}100$. With the budget fixed at $N{=}8$, the best trajectory
also improves as the enforcement strength grows, by up to $4.8$ points on Alpamayo-R1, $8.1$
on Alpamayo~1.5 and $15.9$ on OneVL (\Cref{tab:oracle_w}). The one exception is a single
enforced trajectory without any selection ($N{=}1$), which is below the base one on all
three models, so the benefit of REnF needs a selection step.

\textbf{The scorer is the limitation.}
The main limitation of our method is the scorer. VLATS is trained to rank the trajectories of
a VLA and is meant to work across datasets, and it does select better trajectories than the
base model produces. It does not select the best ones on extreme-driving and
out-of-distribution scenes. On navhard, which is extreme driving for OneVL and out of
distribution for Alpamayo-R1, VLATS reaches only $50\%$ of the oracle headroom at $N{=}50$ on
OneVL and $52\%$ at $N{=}80$ on Alpamayo-R1, which leaves $10.6$ and $15.9$ points between the
selected rollout and the best rollout of the same pool (\Cref{tab:bon_ref_oracle}). The gap
grows with the budget, from $4.0$ to $10.6$ points on OneVL: the candidates keep improving and
the selection does not keep up. The oracle reads the EPDMS of every rollout and is not
available at test time, so it is an upper bound on what a scorer can reach. A scorer that
ranks VLA trajectories reliably on extreme-driving and out-of-distribution scenes would turn
this headroom into benchmark score without any change to REnF, and we leave it to future
work.

\section{Qualitative Results}
\label{sec:apx-qual-bon}

\begin{figure*}[t]
\centering
\includegraphics[width=\textwidth]{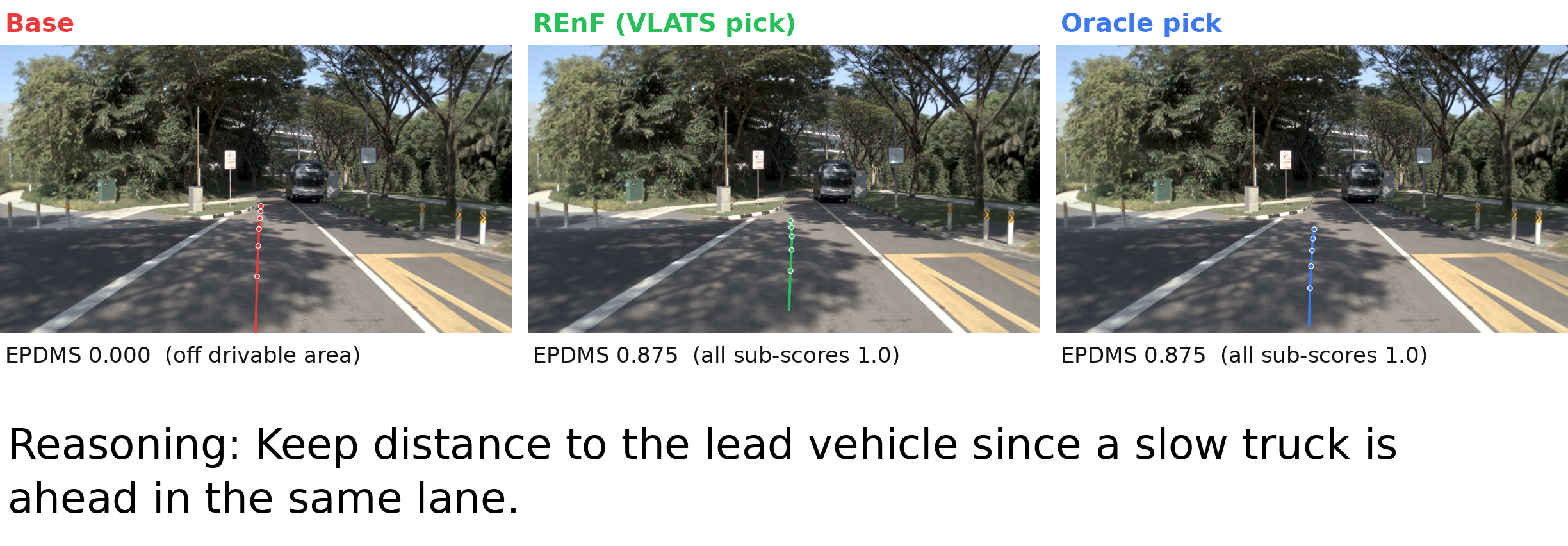}\\[4pt]
\includegraphics[width=\textwidth]{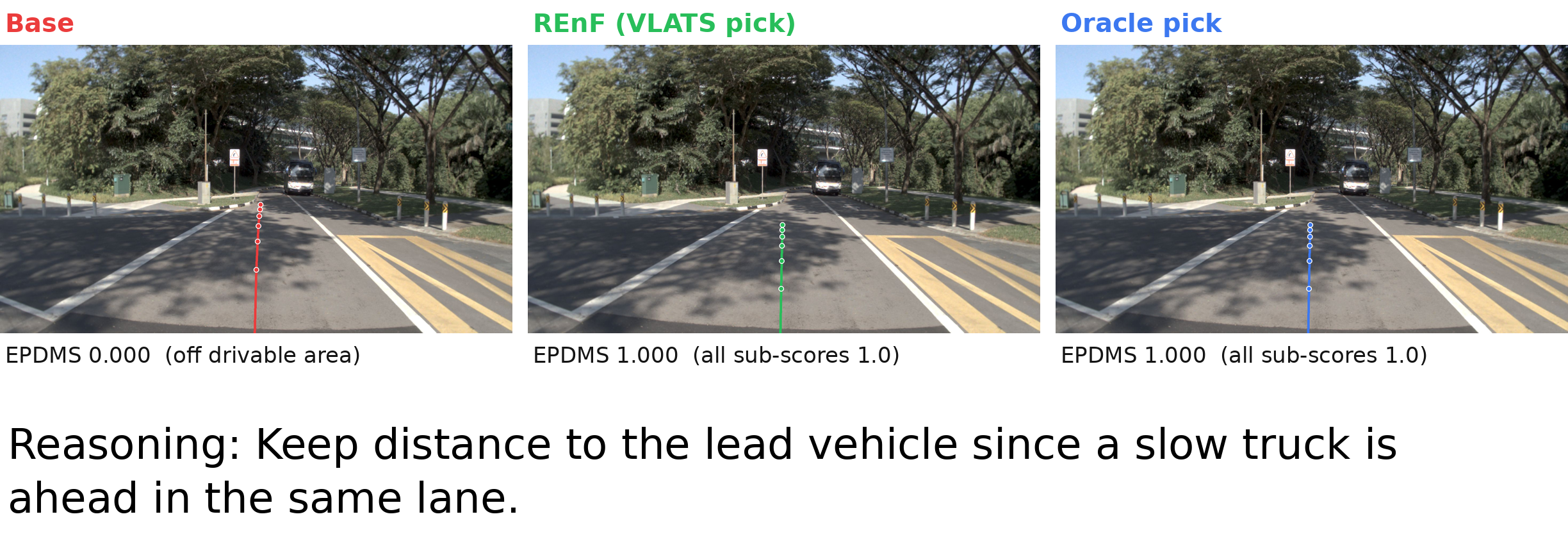}
\caption{\textbf{Qualitative results on Alpamayo~1.5, slow truck ahead.} Each row is one scene: the base
trajectory ($N{=}1$, red), the rollout that VLATS picks from $N{=}80$ REnF rollouts (green) and the oracle pick of the same pool (blue), with the
EPDMS under each panel and the reasoning below. In both scenes the reasoning asks to keep
distance to a slow truck in the same lane. The base trajectory leaves the drivable area
(EPDMS $0.0$), and the selected REnF rollout stays in the lane behind the truck
(EPDMS $1.0$).}
\label{fig:qual-bon-truck}
\end{figure*}

\begin{figure*}[t]
\centering
\includegraphics[width=\textwidth]{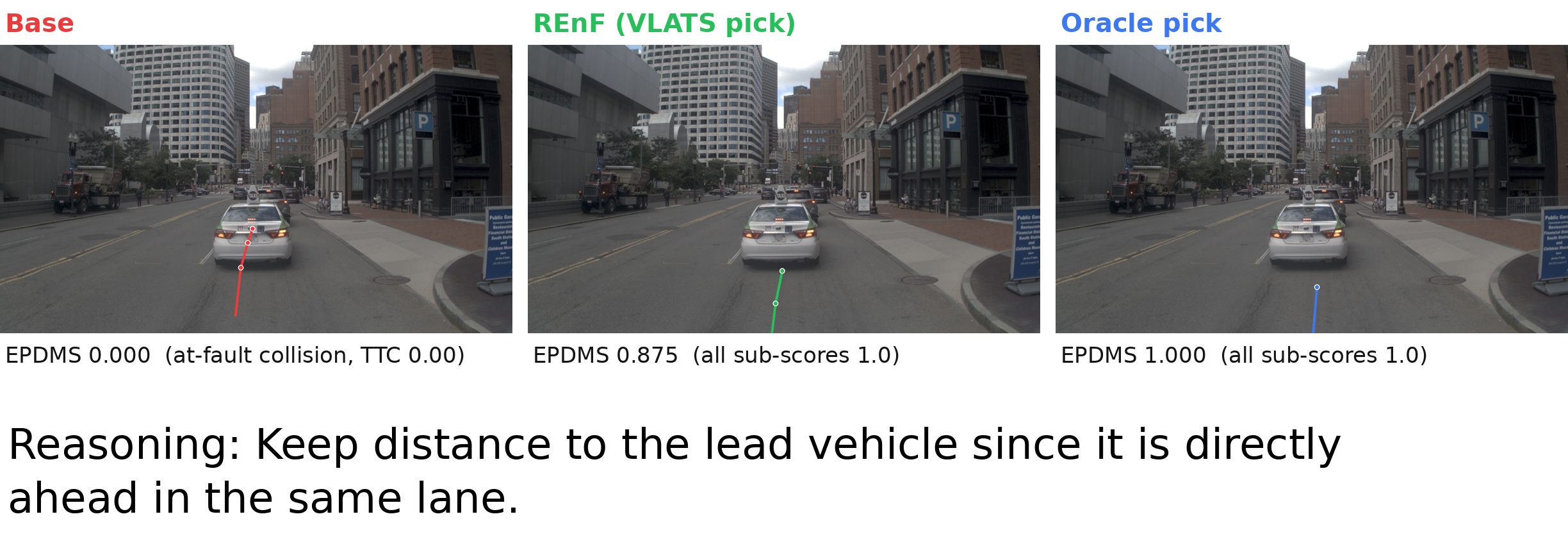}\\[4pt]
\includegraphics[width=\textwidth]{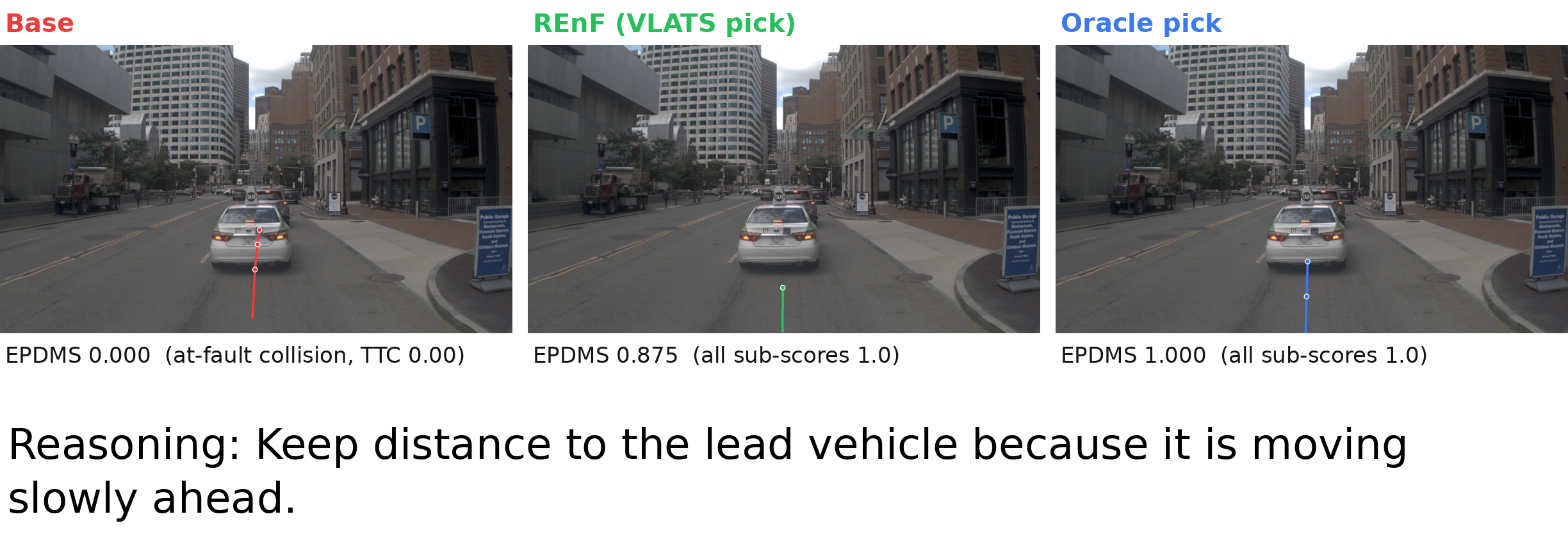}
\caption{\textbf{Qualitative results, lead vehicle in a city street.} Panels as in
\Cref{fig:qual-bon-truck}. In both scenes the reasoning asks to keep distance to the lead
vehicle directly ahead. The base trajectory runs into it (at-fault collision,
EPDMS $0.0$), and the selected REnF rollout keeps behind it (EPDMS $1.0$).}
\label{fig:qual-bon-city}
\end{figure*}

\begin{figure*}[t]
\centering
\includegraphics[width=\textwidth]{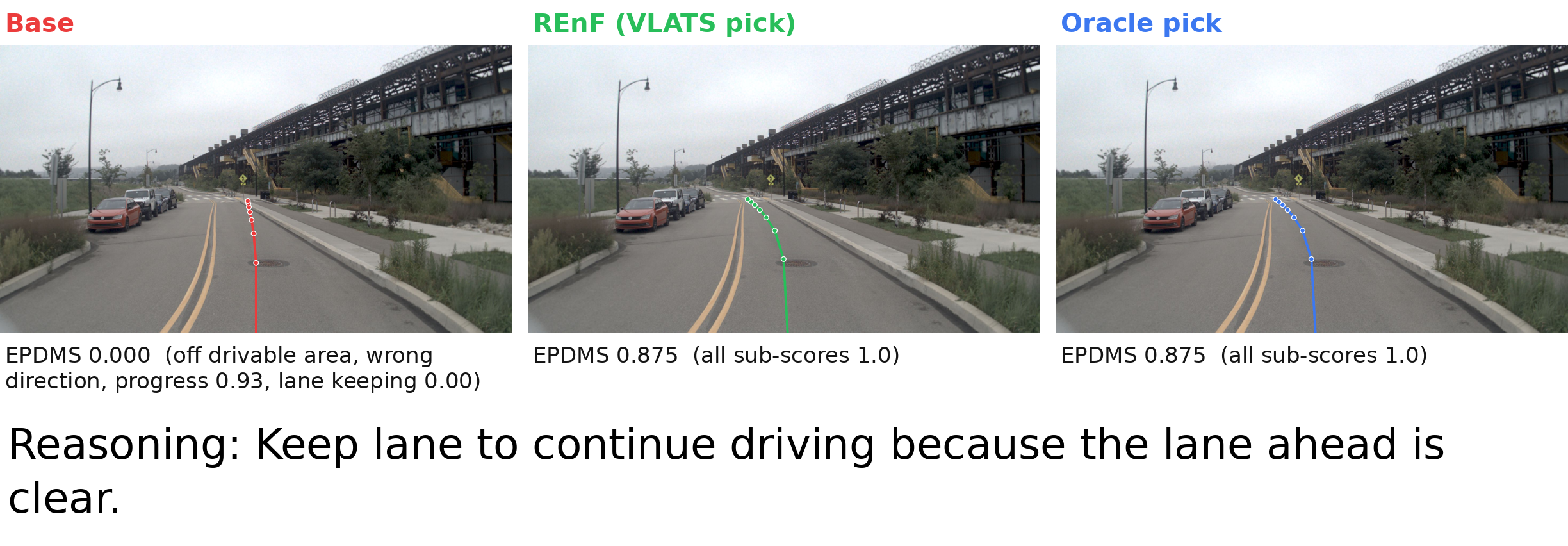}\\[4pt]
\includegraphics[width=\textwidth]{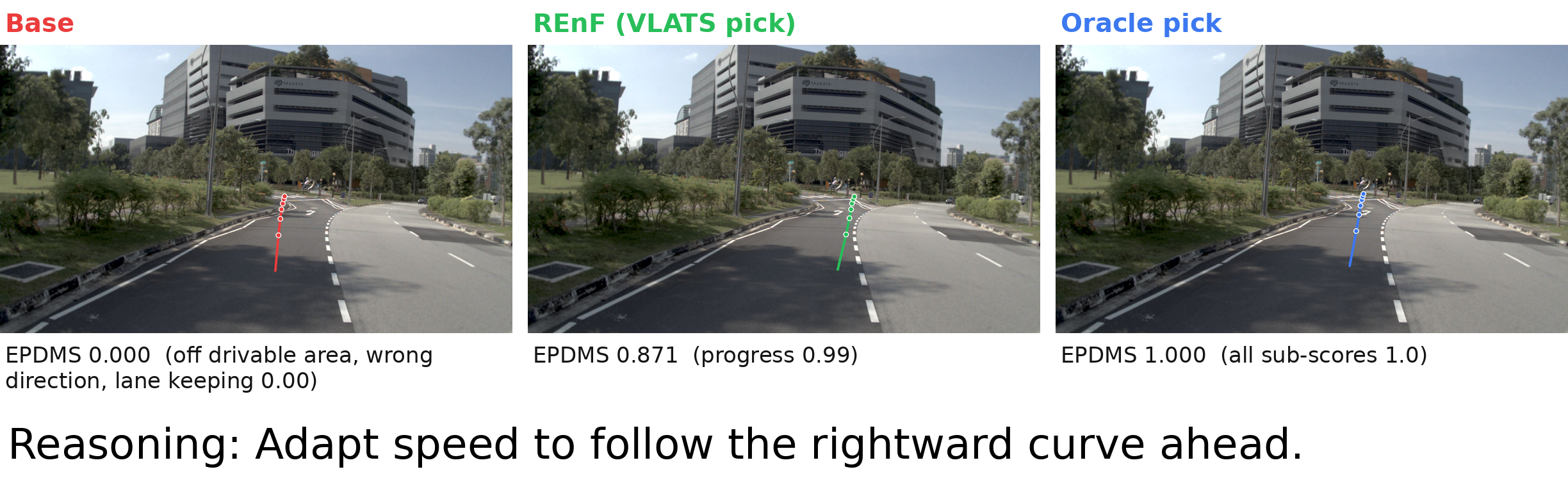}\\[4pt]
\includegraphics[width=\textwidth]{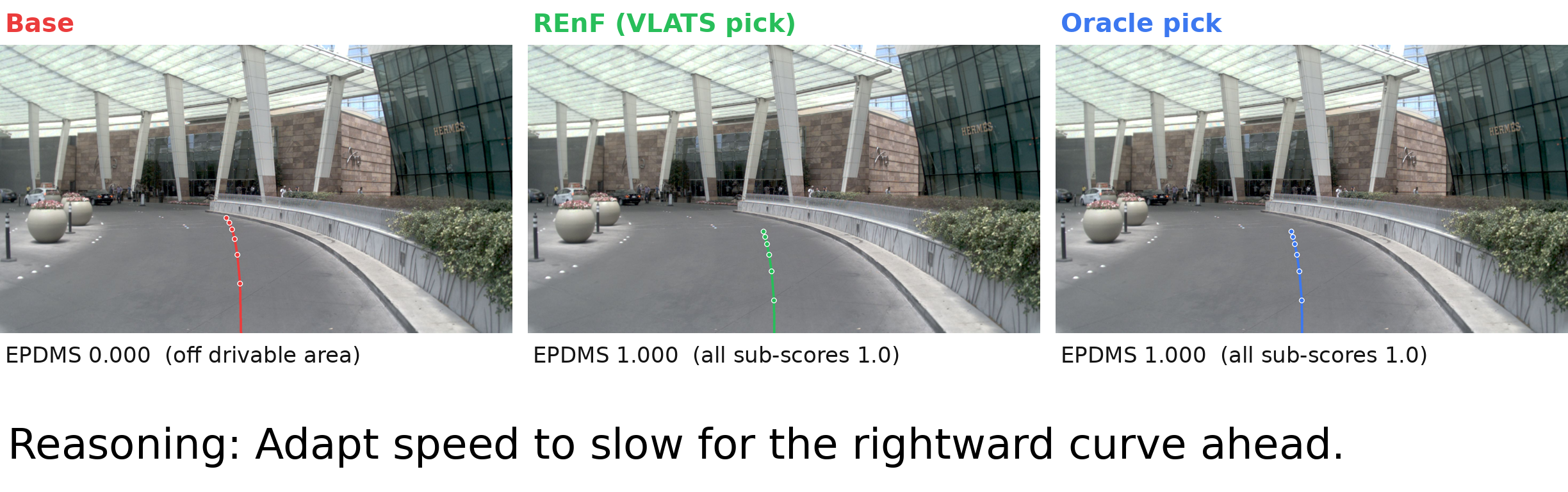}
\caption{\textbf{Qualitative results, lane keeping and curves.} Panels as in
\Cref{fig:qual-bon-truck}. \textbf{Top:} the reasoning says to keep the lane because it is
clear; the base trajectory leaves the drivable area against the driving direction
(EPDMS $0.0$), and the selected REnF rollout stays in the lane (EPDMS $1.0$).
\textbf{Middle and bottom:} the reasoning asks to adapt speed for a rightward curve; the
base trajectory leaves the drivable area (EPDMS $0.0$), and the selected REnF rollout
follows the curve (EPDMS $0.996$ and $1.0$).}
\label{fig:qual-bon-curve}
\end{figure*}

\Cref{fig:qual-bon-truck,fig:qual-bon-city,fig:qual-bon-curve} show qualitative results on
Alpamayo~1.5 for the best-of-$N$ selection of \Cref{sec:apx-bon-oracle} at $N{=}80$. Each scene has three
panels: the base trajectory ($N{=}1$, red), the rollout that VLATS picks from the REnF pool
(green) and the oracle pick from the same pool (blue), with the EPDMS of each trajectory
under its panel and the reasoning of the scene below. In all seven scenes the base
trajectory scores an EPDMS of $0.0$, by leaving the drivable area or by an at-fault
collision with the lead vehicle, while the reasoning names what the trajectory has to
respect. The rollout selected from the REnF pool follows the reasoning and scores $1.0$ in
six scenes and $0.996$ in the seventh.

\end{document}